\documentclass[11pt]{article}
\usepackage{spavla_arxiv}

\usepackage{amsmath,amsfonts,bm}

\def\eqref#1{equation~\ref{#1}}

\def\1{\bm{1}}

\DeclareMathAlphabet{\mathsfit}{\encodingdefault}{\sfdefault}{m}{sl}
\SetMathAlphabet{\mathsfit}{bold}{\encodingdefault}{\sfdefault}{bx}{n}

\usepackage{hyperref}
\usepackage{url}
\usepackage{enumitem}
\usepackage{booktabs}
\usepackage{amssymb}
\usepackage{fontawesome5}

\newcommand{\spavlaurlpage}{https://blinleaf.github.io/spavla/}
\newcommand{\spavlaurlblog}{https://blinleaf.github.io/blog/2026/spavla/}
\newcommand{\spavlaurlcode}{https://github.com/blinleaf/SpaVLA}
\newcommand{\spavlaurldata}{https://huggingface.co/datasets/binwang02/ManiSpatial-565K}
\newcommand{\spavlaurlmodels}{https://huggingface.co/binwang02/SpaVLA-6B}
\newcommand{\spavlaurlbench}{https://github.com/blinleaf/SimplerEnv-Spatial}

\headerlogos{\headerlogo{\includegraphics[height=\headerlogoheight]{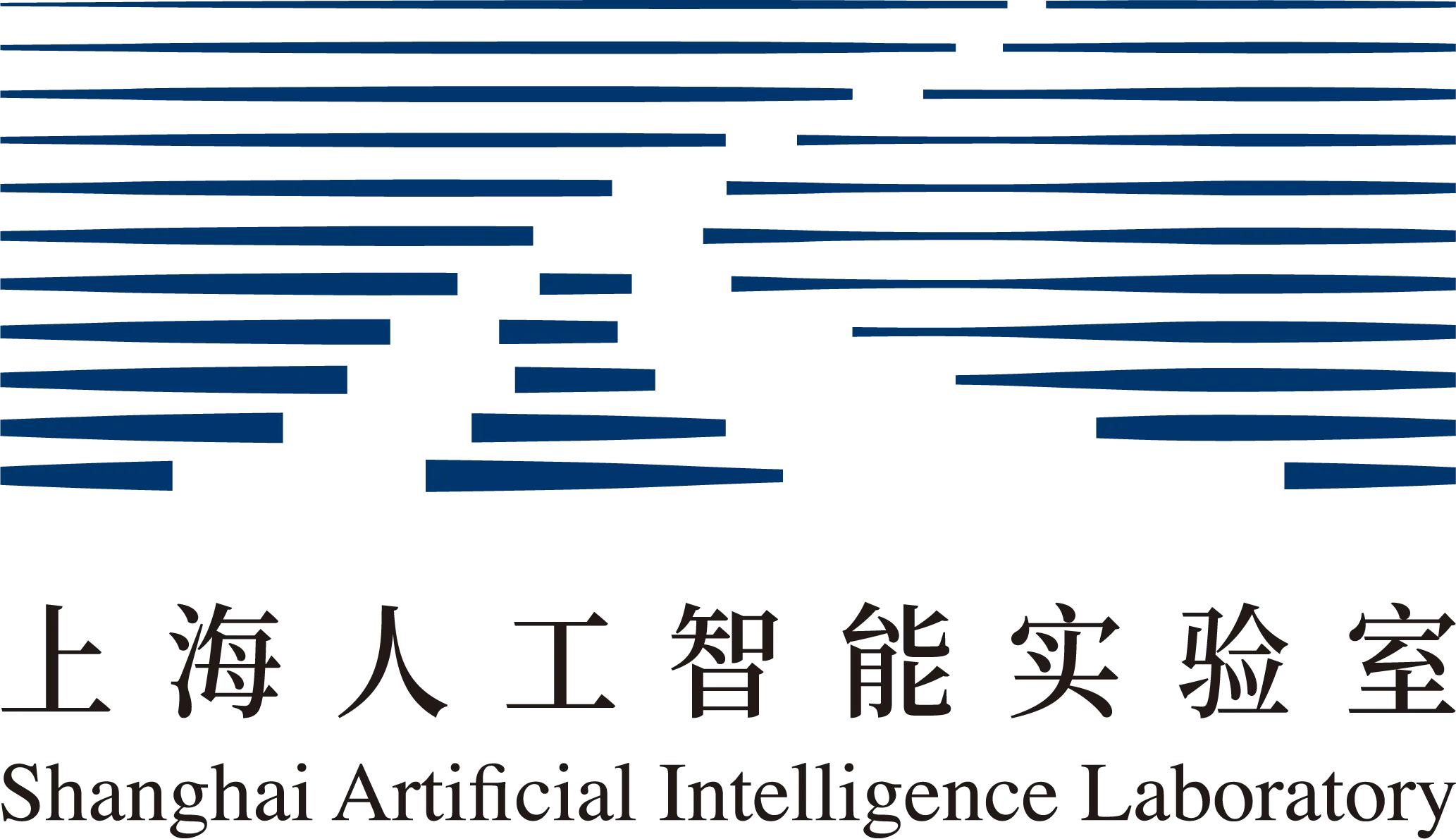}}}{\headerlogo{\includegraphics[height=\headerlogoheight]{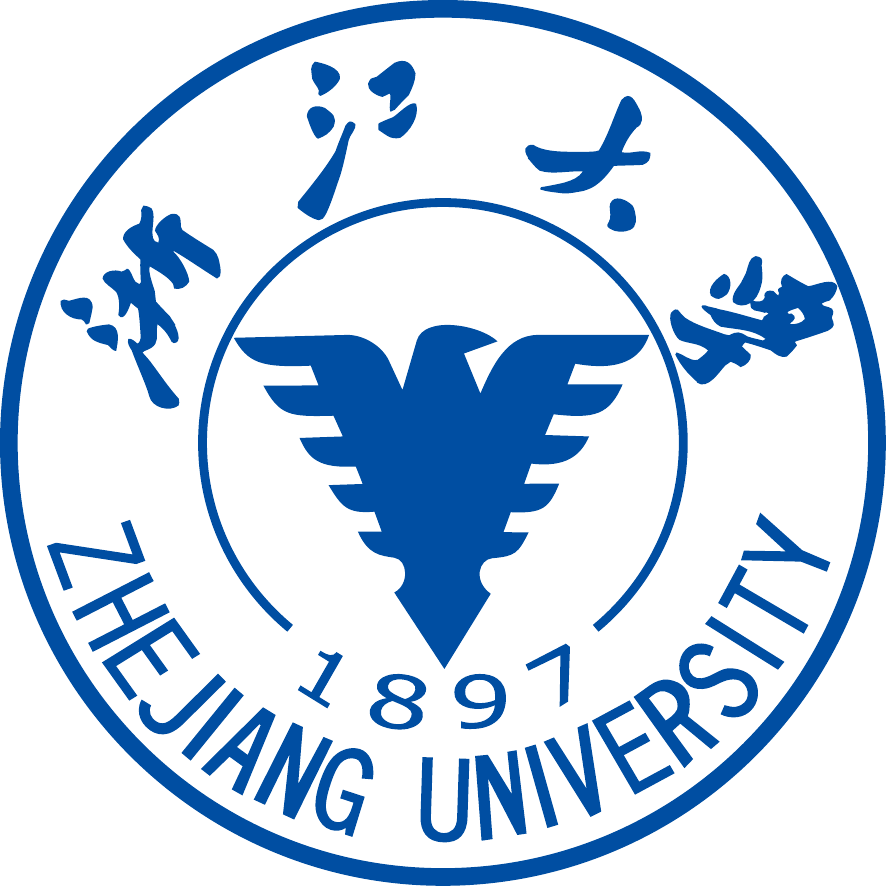}}\hspace{\headerlogogap}\headerlogo{\includegraphics[height=\headerlogoheight]{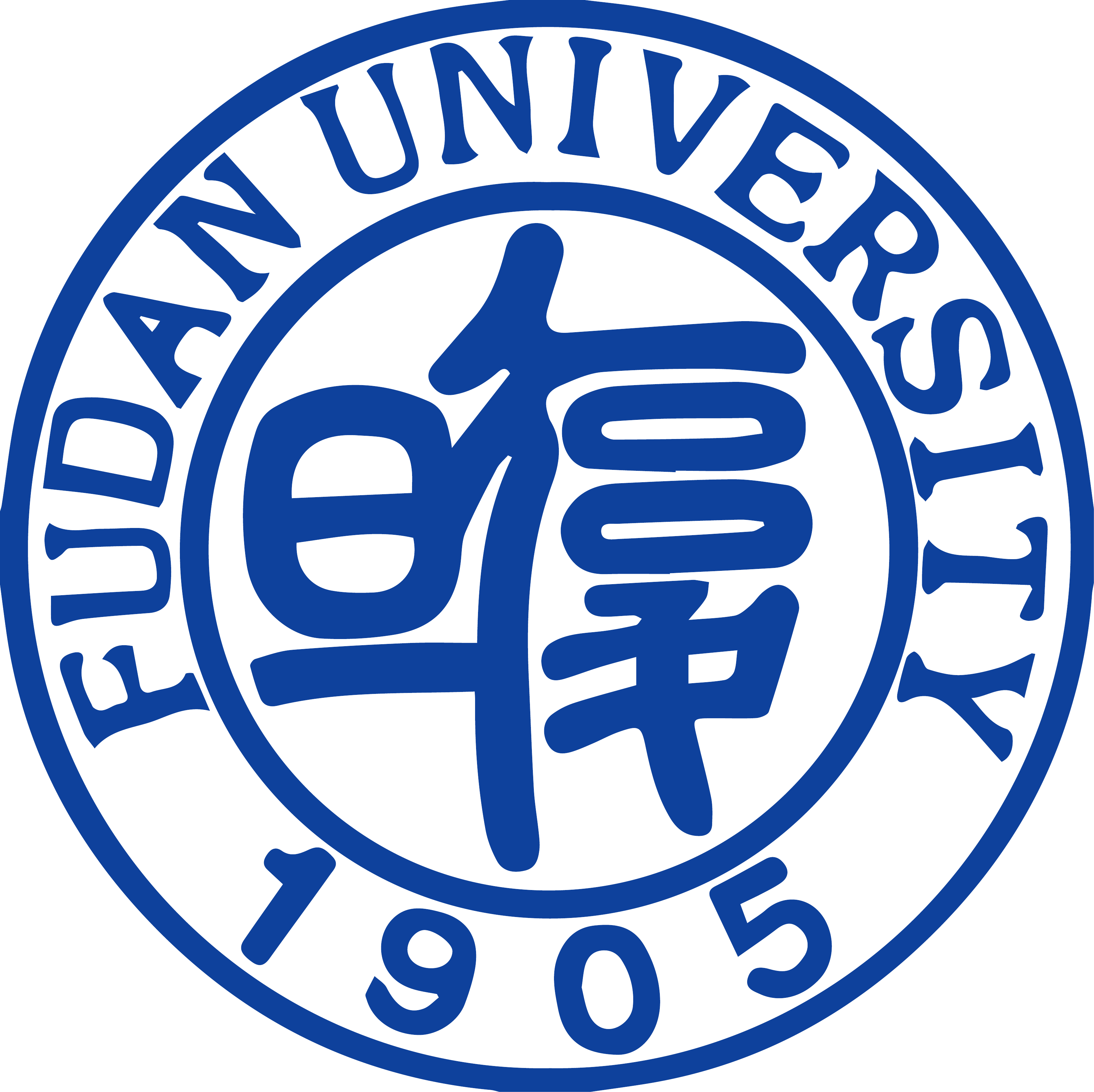}}\hspace{\headerlogogap}\headerlogo{\includegraphics[height=\headerlogoheight]{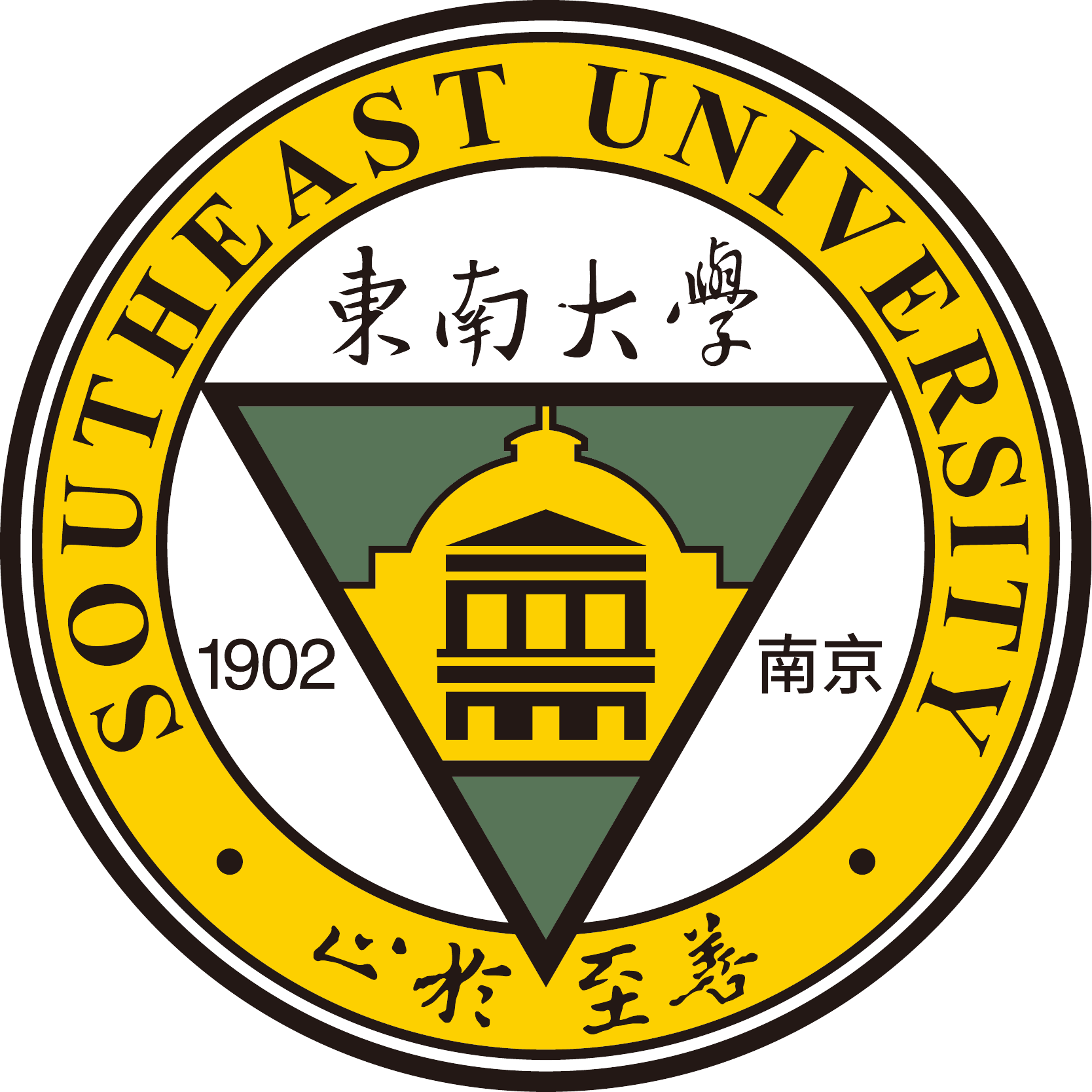}}\hspace{\headerlogogap}\headerlogo{\includegraphics[height=\headerlogoheight]{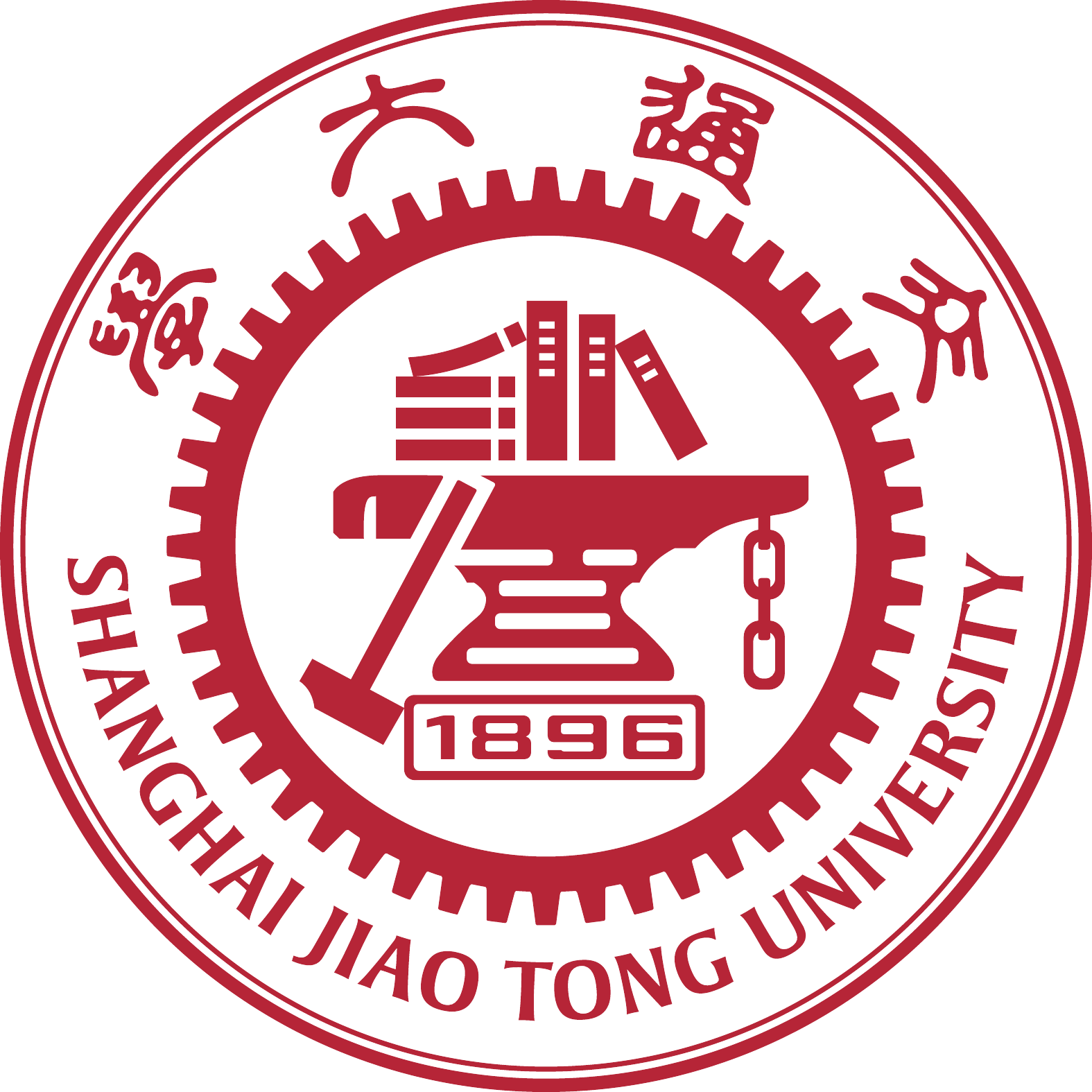}}\hspace{\headerlogogap}\headerlogo{\includegraphics[height=\headerlogoheight]{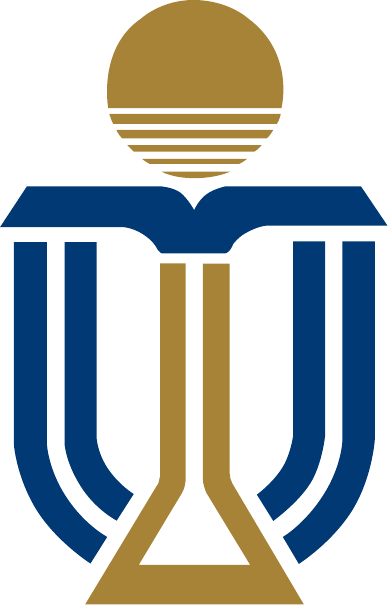}}}

\let\titleold\title
\renewcommand{\title}[1]{\titleold{#1}\newcommand{\thetitle}{#1}}

\title{SpaVLA: From Explicit 3D Spatial Understanding to Robotic Manipulation}

\author{\small
Bin Wang\textsuperscript{$1,2,*$}~
Xinyi Chen\textsuperscript{$2,3,*$}~
Mengchen Ma\textsuperscript{$4,*$}~
Pingrui Zhang\textsuperscript{$3$}~
Weipeng Zhong\textsuperscript{$2,5$}~
Xiaoxu Xu\textsuperscript{$2$}\\
\small
Jingli Lin\textsuperscript{$5$}~
Shuai Yang\textsuperscript{$6$}~
Jiafei Cao\textsuperscript{$2$}~
Jingbo Wang\textsuperscript{$2$}~
Kailin Li\textsuperscript{$2,\dagger$}~
Weinan Zhang\textsuperscript{$2,5,\dagger$}\\
\small
\vspace{-.3em}
\rule{.38\textwidth}{.7pt}
\\
\footnotesize
$^{1}$Zhejiang University ~~
$^{2}$Shanghai Artificial Intelligence Laboratory ~~
$^{3}$Fudan University ~~
$^{4}$Southeast University\\
\footnotesize
$^{5}$Shanghai Jiao Tong University ~~
$^{6}$The Hong Kong University of Science and Technology\\
\footnotesize
$^*$Core Contributors, $^{\dagger}$Corresponding authors.\\[0.5em]
\small
{\color{darkcontrarycolor}%
\faGlobe~\href{\spavlaurlpage}{Project Page}\hspace{1.15em}%
\faNewspaper~\href{\spavlaurlblog}{Blog}\hspace{1.15em}%
\faGithub~\href{\spavlaurlcode}{Code}\hspace{1.15em}%
\faDatabase~\href{\spavlaurldata}{Data}\hspace{1.15em}%
\faCube~\href{\spavlaurlmodels}{Models}\hspace{1.15em}%
\faChartBar~\href{\spavlaurlbench}{Benchmark}}\\
}

\newcommand{\method}{SpaVLA}
\newcommand{\data}{ManiSpatial-565K}

\usepackage{graphicx}
\usepackage{booktabs}
\usepackage{xcolor}
\usepackage{caption}

\usepackage{multirow}
\usepackage{wrapfig}
\usepackage{subcaption}

\makeatletter
\@ifundefined{spavlaheaderoffset}{%
  \newlength{\spavlaheaderoffset}%
}{}
\makeatother

\providecommand{\spavlaheadspan}[1]{}
\renewcommand{\spavlaheadspan}[1]{%
  \multirow[c]{3}{*}[-\spavlaheaderoffset]{#1}%
}

\newsavebox{\spavlaunderstandingbox}
\newsavebox{\spavlatabonebox}
\newsavebox{\spavlatabtwobox}
\newlength{\spavlacommonwidth}

\begin{document}

\begin{titlebox}
  \maketitle
  \vspace{-1.6em}
  \tcbline
  \begin{minipage}[t]{1.0\linewidth}
    \centering
    \includegraphics[width=\linewidth]{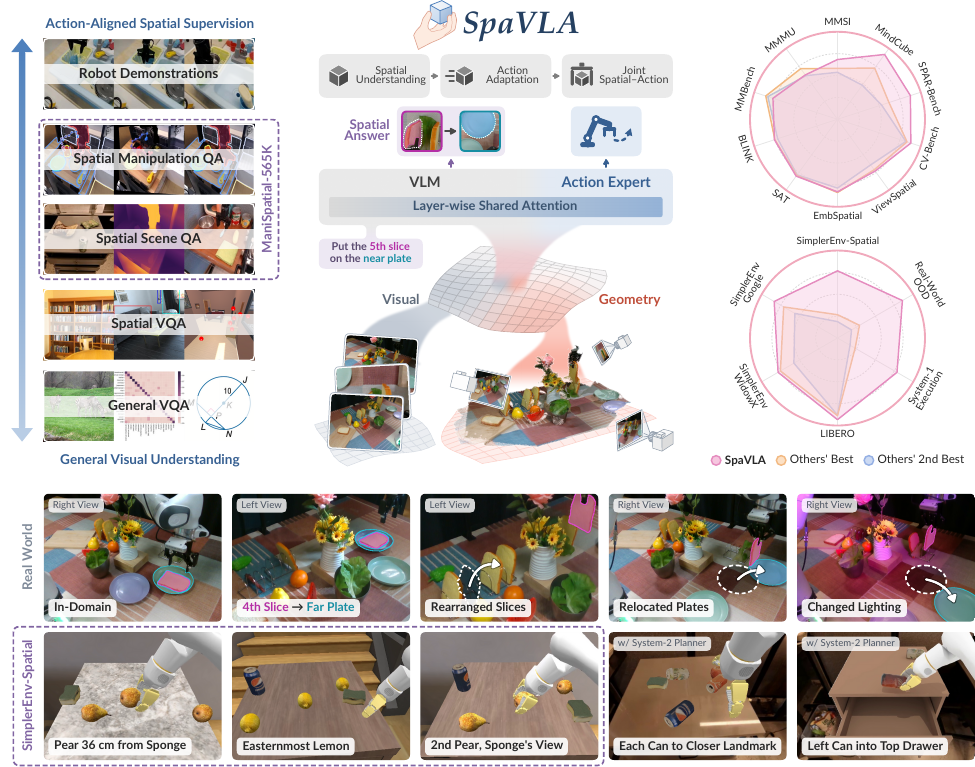}
    \captionof{figure}{
        \textbf{\method~grounds robot actions in explicit 3D spatial understanding.}
        \textbf{\data} provides manipulation-relevant supervision with 565K fine-grained spatial
        QA pairs from 54K robot demonstrations, learned alongside general visual understanding.
        Geometric features are fused into the VLM, which resolves each instruction into an
        \textbf{explicit spatial answer} specifying the target or destination to condition the
        action expert via layer-wise shared attention, while progressive training aligns spatial
        understanding with control. \method~outperforms specialized spatial VLMs on 3D
        understanding and prior VLAs on manipulation, including on our \textbf{SimplerEnv-Spatial}
        benchmark, generalizes across real-world spatial layouts, and serves as an effective
        System~1 executor for high-level planners.
    }
    \label{fig:teaser}
  \end{minipage}
\end{titlebox}

\clearpage
\vspace{3mm}
\begin{abstract}
\vspace{-3mm}
Vision--language--action (VLA) models inherit rich semantic knowledge from pretrained vision--language models (VLMs), yet developing 3D spatial understanding and using it to guide action generation remain challenging.
We propose \textbf{\method}, a spatially enhanced VLA model that connects geometric perception to action generation through explicit, manipulation-relevant 3D spatial understanding.
To provide manipulation-relevant spatial supervision, we construct \textbf{\data}, a trajectory-aligned 3D spatial question-answering (QA) dataset covering scene-level geometry and target-disambiguating manipulation instructions.
Complementing this supervision, \method~fuses multi-level 3D geometric priors from RGB views into both its VLM backbone and action expert, while a progressive training strategy aligns the resulting spatial understanding with robotic control.
At execution time, the VLM resolves spatial instructions into explicit target- or destination-level answers that directly condition the action expert.
To evaluate how well this spatial understanding supports manipulation, we further introduce \textbf{SimplerEnv-Spatial}, a 20-task benchmark for spatial referring and reasoning.
A single \method~checkpoint achieves 48.6\% on MMSI-Bench and 95.1\% on MindCube, with manipulation success rates of 83.1\% on Google Robot under SimplerEnv's Visual Matching and 65.6\% on SimplerEnv-Spatial.
Real-world experiments further demonstrate spatial instruction following under object rearrangement, destination relocation, and illumination changes, while reliable step-level spatial grounding makes \method~an effective System~1 executor for high-level planners in long-horizon, multi-step manipulation.

\end{abstract}

\section{Introduction} \label{sec:intro}

Recent advances in large-scale vision--language pretraining and multimodal instruction tuning have enabled vision--language models (VLMs) to achieve strong performance in visual recognition, language understanding, and multimodal reasoning~\citep{radford2021learning,liu2023visual}.
Building on these advances, vision--language--action (VLA) models such as RT-2~\citep{zitkovich2023rt2}, OpenVLA~\citep{kim2025openvla}, and $\pi_0$~\citep{black2025pi0} extend pretrained VLMs to robot action generation, aiming to transfer visual and semantic knowledge acquired from internet-scale data to language-conditioned robotic manipulation.
Robots must not only identify what to manipulate, but also determine where objects are in 3D, how they relate spatially, and how these relationships should guide their actions.
However, the semantic knowledge inherited from VLMs does not by itself ensure this fine-grained 3D spatial understanding \citep{chen2024spatialvlm, cheng2024spatialrgpt}.

Recent efforts have strengthened spatial capabilities in VLAs by incorporating 3D geometric priors and improving image-plane grounding.
SpatialVLA~\citep{qu2025spatialvla} injects 3D positional information into visual representations, while Spatial Forcing~\citep{li2025spatialforcing} aligns policy features with representations from a pretrained 3D foundation model.
These mechanisms enrich policy features with geometric cues, but do not directly supervise the VLM to express manipulation-relevant 3D properties and spatial relations.
Reconstructing task regions~\citep{song2025reconvla} and predicting points, boxes, and trajectories~\citep{chen2025internvla} also improve 2D grounding.

However, these spatial supervision targets primarily describe image-plane regions and coordinates, rather than explicitly characterizing object depth, physical size, and 3D spatial relationships.
This motivates us to combine 3D geometric representations with manipulation-relevant spatial supervision, so that the VLM learns to interpret and express task-relevant 3D properties and relationships, and the VLA uses this understanding to guide action generation.

To this end, we introduce \textbf{\method}, a spatially enhanced VLA framework for robotic manipulation (see Figure~\ref{fig:teaser}).
We first strengthen the VLA's 3D spatial understanding by enhancing its VLM backbone with manipulation-relevant supervision and geometric representations.
To provide this supervision, we construct \textbf{\data}, a fine-grained 3D spatial question-answering (QA) dataset aligned with robot manipulation trajectories.
Spatial Scene QA teaches the VLM to describe 3D properties and spatial relationships, while Spatial Manipulation QA teaches it to use spatial information to identify the intended manipulation target or operation.
Complementing this supervision, \method~fuses multi-level 3D geometric priors extracted from RGB views via VGGT~\citep{wang2025vggt} into both its VLM backbone and action expert, providing cues for interpreting these properties and relationships.
We then align this enhanced spatial understanding with robotic control through a progressive training strategy that incorporates joint learning of spatial QA and action prediction.
Beyond joint optimization, the VLM resolves the spatial instruction into an explicit target or destination, and this generated answer explicitly conditions the action expert~\citep{zawalski2024ecot,instructvla}, enabling \method~to use the learned 3D spatial information to guide action generation.
To evaluate how well this spatial understanding supports manipulation, we further introduce \textbf{SimplerEnv-Spatial}, a 20-task benchmark for spatial referring and reasoning.
By assessing spatial instruction following through manipulation success, this benchmark complements public spatial-understanding benchmarks and standard SimplerEnv evaluations.

Empirically, a single \method~checkpoint achieves 48.6\% accuracy on MMSI-Bench and 95.1\% on MindCube, while reaching 65.6\% task success on SimplerEnv-Spatial (+28.3 points over the strongest baseline).
On a Franka Research~3 robot, \method~reaches 83.3\% success on occluded ordinal rearrangement and 68.8\% under $>20$\,cm destination shifts where baselines score 0.0\%.
Counterfactual answer interventions further confirm that spatial answers actively steer target selection, and pairing \method~as a System~1 executor with a System~2 planner reaches 69.0\% success on multi-step manipulation, compared with 37.0\% for InternVLA-M1.

\noindent Our main contributions are as follows:
\begin{itemize}[leftmargin=*, labelsep=0.5em, topsep=3pt, itemsep=2pt, parsep=0pt]
    \item We propose \textbf{\method}, a spatially enhanced VLA framework that integrates geometric representations with visual--semantic features to strengthen manipulation-relevant 3D spatial understanding and uses VLM-generated spatial answers to condition action generation.

    \item We construct \textbf{\data}, a fine-grained 3D spatial QA dataset aligned with robot manipulation trajectories. It provides supervision for understanding 3D properties and spatial relationships, as well as resolving spatial instructions into explicit manipulation targets or operations.

    \item We introduce a \textbf{progressive training strategy} that strengthens the VLM's spatial capabilities, then aligns this understanding with robotic control by jointly learning spatial QA and action prediction.

    \item We introduce \textbf{SimplerEnv-Spatial}, a 20-task benchmark evaluating spatial referring and reasoning via manipulation, on which \method~achieves 65.6\% versus 37.3\% for the strongest adapted baseline.
\end{itemize}

\section{Related Work} \label{sec:related}

\noindent\paragraph{Spatial reasoning in multimodal language models.}
Recent work improves spatial reasoning in VLMs through spatial supervision, geometry-aware representations, and explicit reasoning.
SpatialVLM~\citep{chen2024spatialvlm} scales spatial question answering through automatically generated 3D annotations, while RoboSpatial~\citep{song2025robospatial} provides robotics-oriented spatial supervision across multiple reference frames.
SpatialRGPT~\citep{cheng2024spatialrgpt} combines region-level supervision with depth-aware visual features to support grounded spatial reasoning.
To incorporate geometric priors from RGB observations, VG-LLM~\citep{zheng2025vgllm} and Spatial-MLLM~\citep{wu2025spatialmllm} integrate visual--semantic features with representations from pretrained geometry models.
SpatialStack~\citep{zhang2026spatialstack} further explores hierarchical geometry--language fusion across multiple network layers.
For explicit spatial reasoning, SpatialReasoner~\citep{ma2025spatialreasoner} uses shared 3D representations to connect perception, geometric computation, and reasoning.

\noindent\paragraph{Spatially enhanced VLA policies.}
Spatially enhanced VLA policies use enriched representations, spatially guided training, and intermediate reasoning.
PointVLA~\citep{li2025pointvla} injects point-cloud features into the action expert, whereas BridgeVLA~\citep{li2025bridgevla} aligns multi-view projections of 3D observations with 2D heatmap-based action prediction.
SpatialVLA~\citep{qu2025spatialvla} introduces egocentric 3D positional encodings and adaptive spatial action discretization.
FALCON~\citep{zhang2025falcon} conditions a spatially enhanced action head on geometric tokens, while 3D-Mix~\citep{yu2026threedmix} studies semantic-conditioned gated fusion of visual and geometric features.
Through auxiliary supervision, ReconVLA~\citep{song2025reconvla} reconstructs task-relevant image regions to improve visual grounding, while Spatial Forcing~\citep{li2025spatialforcing} aligns intermediate policy representations with geometric features from pretrained 3D models.
RT-2~\citep{zitkovich2023rt2} and $\pi_{0.5}$~\citep{intelligence2025pi05} combine robotic and non-robotic supervision to transfer multimodal knowledge to control.
InternVLA-M1~\citep{chen2025internvla} combines 2D spatial grounding pretraining with spatially guided joint training to preserve and leverage spatial understanding for action generation.
Robo2VLM~\citep{chen2025robo2vlm} constructs spatial and interaction QA from robot sensory information, and InstructVLA~\citep{instructvla} combines QA, relational references, and command rewriting for action learning; ManiSpatial links object-level metric temporal scene graphs, target disambiguation, and demonstration-aligned action supervision.
For intermediate reasoning, ECoT~\citep{zawalski2024ecot} generates embodied reasoning steps before actions, while GraphCoT-VLA~\citep{huang2025graphcotvla} combines structured reasoning with a dynamic 3D pose--object graph.
In contrast, SpaVLA first strengthens 3D spatial understanding through geometric representations and trajectory-aligned 3D QA supervision, then progressively transfers this capability to the action expert.
Its intermediate output is a task-resolving spatial answer that names the intended target or destination and directly conditions the action expert.

\section{Method}
\label{sec:method}

\begin{figure}[t]
    \centering
    \includegraphics[width=\linewidth]
    {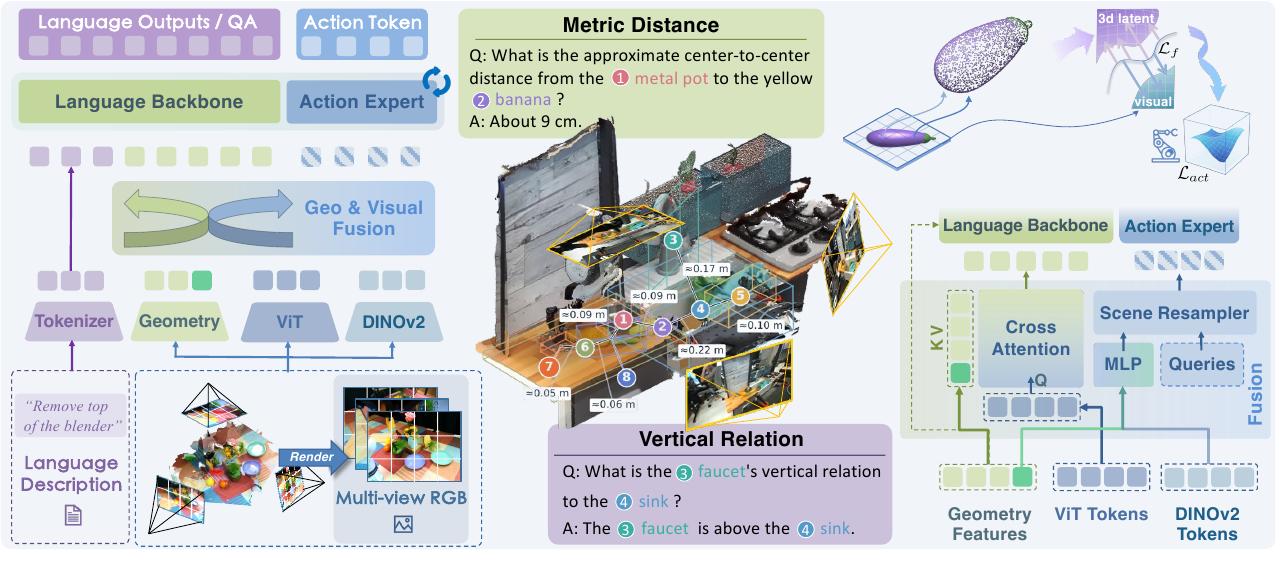}
    \caption{
        \textbf{\method~architecture.}
        Visual--geometric fusion enhances manipulation-relevant
        3D understanding.
        The action expert generates continuous action chunks from
        visual--geometric scene tokens and layer-wise VLM representations,
        including available task-resolving spatial answers.
    }
    \label{fig:spavla_architecture}
\end{figure}

Given current RGB observations $o_t=\{I_t^{(v)}\}_{v=1}^{N_v}$
from $N_v$ camera views and a manipulation instruction or spatial query $u$,
\method~predicts an action chunk $A_t\in\mathbb R^{H\times d_a}$
with horizon $H$ and action dimension $d_a$.
As shown in Figure~\ref{fig:spavla_architecture}, geometric features
augment the VLM and directly condition the action expert.
For answer-conditioned control, the VLM additionally produces a spatial
answer $r_t$ that resolves the intended manipulation target or operation.

\subsection{Geometry-Enhanced Visual-Language Representations}
\label{sec:architecture}

\paragraph{Semantic--geometric feature fusion.}
Qwen3-VL~\citep{qwen3vl} and frozen VGGT~\citep{wang2025vggt}
encode the same views on aligned patch grids.
For each view, let $V$ denote semantic patch features,
$G^{(L_g)}$ final-layer geometry features, and $c$ the camera latent.
The \emph{geometry fusion connector} adds a camera-conditioned residual:
\begin{equation}
\label{eq:geometry_fusion}
V^{+}=V+\mathcal F_{\mathrm{geo}}\!\left(V,G^{(L_g)},c\right).
\end{equation}
Here $\mathcal F_{\mathrm{geo}}$ uses $c$ to modulate the geometry memory
and semantic queries to attend to it through cross-attention.
The \emph{visual token projector} maps $V^{+}$ to language-space tokens.

\paragraph{Visual and geometry DeepStack.}
We retain the backbone's visual DeepStack~\citep{meng2024deepstack,qwen3vl}
and complement it with intermediate VGGT features~\citep{zhang2026spatialstack}.
Separate visual and geometric projectors map corresponding patches
to the same token layout and hidden dimension.
Their outputs are summed and injected at visual-token positions
in selected early language decoder layers.
Module configurations and layer selections appear in
Appendix~\ref{app:spavla_model_details}.

\subsection{Spatially Conditioned Action Generation}
\label{sec:action_generation}

\paragraph{Scene and language conditioning.}
A scene resampler uses learned queries to resample frozen DINOv2
appearance features~\citep{dinov2} and multi-level VGGT features
into fixed-length scene tokens $S_t$.
These tokens enter the action stream alongside noisy-action embeddings.
A dual-stream mixture-of-transformers (MoT), with separate language
and action parameters, couples the action stream to the VLM encoding
of $(o_t,u)$ and, when present, $r_t$.
At each layer $\ell$, the action attention output is
\begin{equation}
\label{eq:action_attention}
O_a^{(\ell)}=\operatorname{Attn}\!\left(
Q_a^{(\ell)},
[K_{\mathrm{vlm}}^{(\ell)};K_a^{(\ell)}],
[V_{\mathrm{vlm}}^{(\ell)};V_a^{(\ell)}]
\right),
\end{equation}
where $Q,K,V$ are queries, keys, and values, and brackets denote
concatenation. Subscripts distinguish the VLM and action streams.
The VLM remains causal and does not attend to actions;
action-stream attention is bidirectional.
Thus, the action expert accesses explicit spatial-answer representations alongside direct scene features across all layers.

\paragraph{Flow-based action prediction.}
The action expert generates chunks through a conditional flow
from Gaussian noise~\citep{black2025pi0}.
For answer-conditioned inference, the VLM first generates $r_t$
from $(o_t,u)$; the completed context is re-encoded to cache its
layer-wise keys and values for action sampling via Euler integration.
Direct instruction control omits answer generation.
Neither annotated answers nor future observations are required
(Appendix~\ref{app:spavla_inference}).
In answer-conditioned mode, answer generation occurs once per evaluated
episode, and steady-state answer-conditioned latency is comparable to
direct instruction-to-action prediction
(Appendix Table~\ref{tab:app_latency}).

\subsection{Progressive Spatial-to-Action Training}
\label{sec:training}
\label{sec:spatial_supervision}

\paragraph{Supervision and objectives.}
Using the annotations in Section~\ref{sec:data_construction},
Spatial Scene QA supervises its annotated frame, while accepted
Spatial Manipulation QA pairs are associated with
current-observation action windows from the same demonstration,
preserving the recorded action targets.
Episodes without accepted pairs retain their original instructions.
Although annotation may consult trajectory endpoints, this action route
receives only current observations.
Training minimizes
\begin{equation}
\label{eq:joint_loss}
\mathcal L=\lambda_{\mathrm{text}}\mathcal L_{\mathrm{text}}
+\lambda_{\mathrm{act}}\mathcal L_{\mathrm{act}},
\end{equation}
where $\mathcal L_{\mathrm{text}}$ is cross-entropy over supervised
assistant tokens and $\mathcal L_{\mathrm{act}}$ is the mean absolute
error between predicted and target flow velocities, averaged over valid
action dimensions and timesteps.
Each example activates only its available supervision;
no geometric reconstruction loss is used.
Flow targets, loss weights, and sampling details appear in
Appendix~\ref{app:spavla_optimization}.

\paragraph{Stage 1: Spatial understanding enhancement.}
Spatial QA and general VQA train the language backbone, visual projectors, and geometry modules via $\mathcal L_{\mathrm{text}}$, keeping the semantic vision encoder frozen.

\paragraph{Stage 2: Action adaptation.}
Starting from the pretrained action branch, we train language-attention
LoRA adapters~\citep{hu2022lora}, the scene resampler, and the action expert,
keeping other VLM parameters frozen.
\emph{Action-only adaptation} uses $\mathcal L_{\mathrm{act}}$;
\emph{LoRA-based co-training} then introduces VQA and robotic supervision
under the joint objective.
Trajectory QA on observation pairs teaches the VLA to describe the
motion and actions between them, and Stage~3 then connects such answers
to the action expert.

\paragraph{Stage 3: Joint spatial--action fine-tuning.}
After merging LoRA, we jointly fine-tune the full VLM,
scene resampler, and action expert on VQA, direct-action examples,
and Spatial Manipulation QA aligned with action windows.
For these examples, teacher-forced spatial answers become
visible to the action expert, and action gradients propagate through
layer-wise VLM keys and values to update its representations.
VGGT and DINOv2 remain frozen throughout.

\section{Grounding Spatial Reasoning in Manipulation}
\label{sec:data_construction}

\begin{wrapfigure}[20]{R}{0.47\textwidth}
    \centering
    \vspace{-8pt}
    \includegraphics[width=\linewidth]{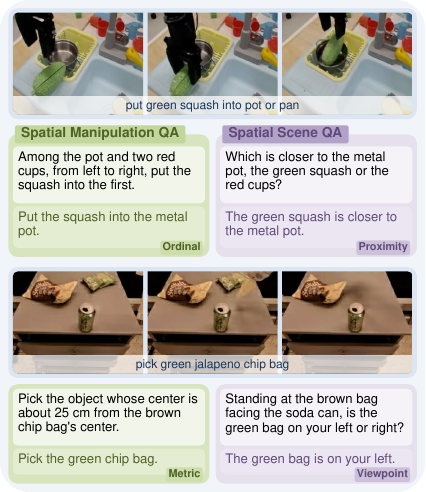}
    \vspace{-4pt}
    \caption{
        ManiSpatial-565K examples.
        Each illustrated Bridge or Fractal demonstration includes
        one Spatial Manipulation QA pair and one Spatial Scene QA
        pair. Tags indicate corresponding skills.
    }
    \label{fig:spavla_dataset_qa}
\end{wrapfigure}

Robot demonstrations leave spatial relations largely implicit, although these relations are essential for selecting among candidate objects or destinations.
We introduce \textbf{ManiSpatial-565K} to provide explicit spatial supervision and \textbf{SimplerEnv-Spatial} to evaluate spatially constrained manipulation.

\subsection{ManiSpatial-565K}

\paragraph{Spatial supervision.}
We augment robot demonstrations with two complementary types of Spatial QA (Figure~\ref{fig:spavla_dataset_qa}).
\textbf{Spatial Manipulation QA} reformulates a demonstrated instruction using spatial constraints.
For the manipulated object, the placement destination, or both, removing the constraints must leave multiple admissible candidates and retaining them a unique one, while preserving the demonstrated target and action intent.
The answer resolves these constraints into an explicit manipulation instruction.
\textbf{Spatial Scene QA} asks about frame-level geometry and may concern any clearly visible object.
It additionally covers \emph{action planning}: the direction and distance the gripper must move to reach a target.
Both QA types cover \emph{relative relations} (direction, proximity comparison, and ordinal position), \emph{metric relations} (distance, optionally combined with direction), and \emph{spatial reasoning} (composed relations, imagined viewpoints, and hypothetical camera turns).
In total, ManiSpatial-565K contains 565,305 Spatial QA pairs from 54,000 Bridge, Fractal, and DROID demonstrations, including 251,057 Spatial Manipulation QA and 314,248 Spatial Scene QA (Appendix Table~\ref{tab:data_sources}).

\begin{figure}[t]
    \centering
    \includegraphics[width=\linewidth]{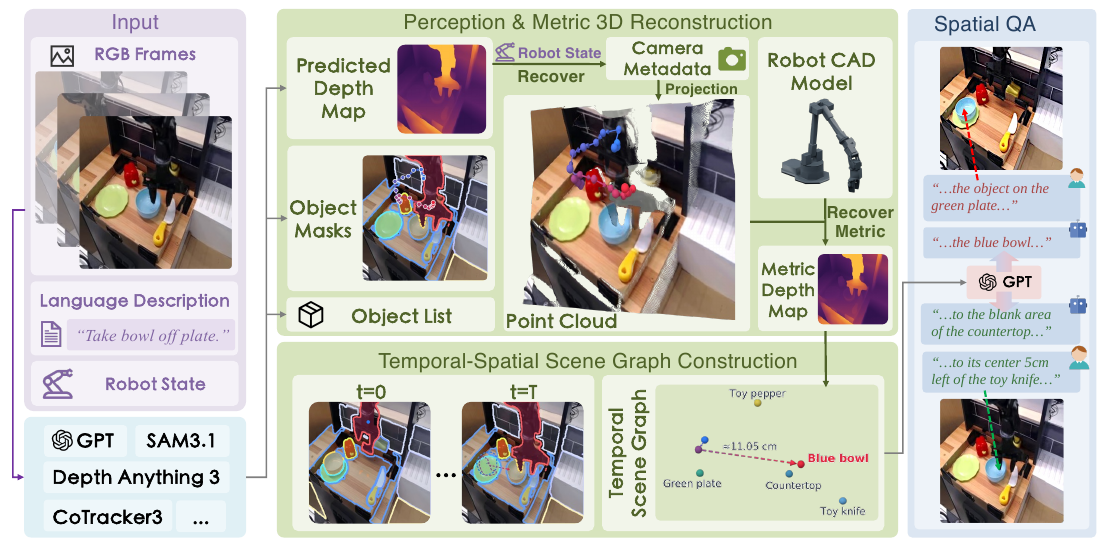}
    \caption{
        Our spatial data construction pipeline.
        Robot trajectories undergo metric 3D reconstruction
        and temporal-spatial scene graph construction to generate
        Spatial QA annotations.
    }
    \label{fig:data_pipeline}
\end{figure}

\paragraph{Data construction.}
As shown in Figure~\ref{fig:data_pipeline}, we recover object-level geometry from robot trajectories using visual observations and depth, then organize object attributes and spatial relations into temporal scene graphs.
These graphs support QA and instruction generation.
We filter ambiguous or inconsistent annotations through checks of object identity, temporal consistency, and spatial relations.
A human audit accepts 93.5\% of 1,406 QA pairs, and directional relations agree with DROID sensor-depth-derived references in 97.3\% of judgments (Appendix~\ref{app:data_quality}).
The graphs are used only for offline annotation.
Appendix~\ref{sec:supp data pipeline} provides full pipeline construction details and dataset statistics, and Appendix~\ref{app:data_geometric_consistency} evaluates cross-view 3D geometric reproducibility.

\subsection{SimplerEnv-Spatial}
\label{sec:simplerenv_spatial}

Built on SimplerEnv~\citep{simplerenv}, \textbf{SimplerEnv-Spatial} evaluates spatial target and destination selection with the Google Robot.
Each instruction uniquely identifies the intended object or destination through spatial constraints; removing these constraints leaves multiple valid candidates.

\begin{wrapfigure}[16]{R}{0.65\textwidth}
    \centering
    \vspace{-14pt}
    \includegraphics[width=\linewidth]{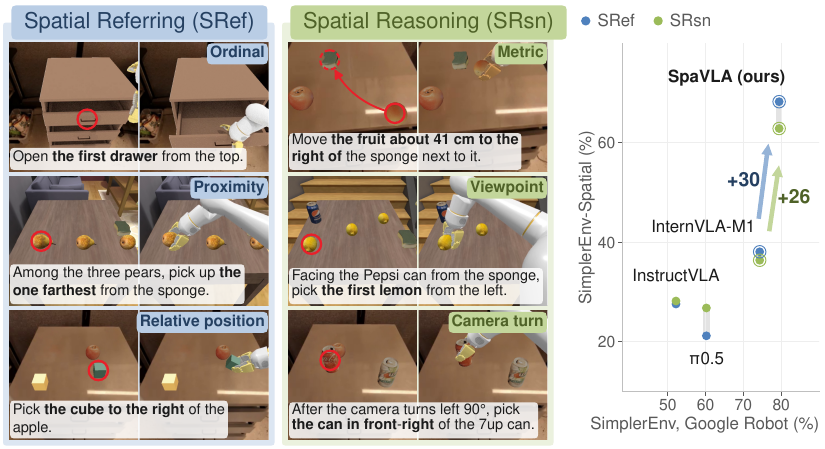}
    \vspace{-4pt}
    \caption{SimplerEnv-Spatial comprises Spatial
    Referring (SRef) and Spatial Reasoning (SRsn) tasks for
    spatially constrained manipulation. The right panel plots each
    model's SimplerEnv-Spatial success against its standard Google
    Robot success, with arrows marking SpaVLA's margin over the strongest evaluated baseline.}
    \label{fig:bench_overview}
\end{wrapfigure}

The benchmark contains 20 tasks covering the spatial skills targeted by our annotations (Figure~\ref{fig:bench_overview}).
\textbf{Spatial Referring (SRef; 10 tasks)} tests directional relations, proximity comparisons, and ordinal selection.
\textbf{Spatial Reasoning (SRsn; 10 tasks)} evaluates metric-distance constraints, alone or combined with direction, as well as reference-frame reasoning under imagined camera turns, alternative viewpoints, or object-defined local compass reference frames.

Instructions are generated from settled simulator states and validated with geometric margins.
Each task uses Visual Matching (VM) or Variant Aggregation (VA), totaling 1,440 trials per model over three seeds.
We report task-averaged suite success and their equally weighted mean; Appendix~\ref{app:simplerenv_spatial} details task definitions and evaluation protocols.

\section{Experiments}
\label{sec:experiments}

Our experiments address four questions:
\textbf{(Q1)} How well does SpaVLA perform on spatial understanding
and manipulation, particularly when spatial relations determine
what to manipulate or where to act?
\textbf{(Q2)} Can it follow spatial instructions under changes in
real-world object arrangements, placement locations, and illumination?
\textbf{(Q3)} How do geometric representations, spatial supervision,
and training choices affect these capabilities, and how do spatial
answers influence action generation?
\textbf{(Q4)} Can SpaVLA serve as an effective and efficient
System~1 executor for a System~2 planner in multi-step manipulation?
We study Q1 through understanding and manipulation benchmarks,
Q2 through real-world generalization, Q3 through ablations and
answer interventions, and Q4 through planner--executor and
direct-control comparisons.

\begin{table*}[!t]

\newcommand{\spavlaSpatialFT}{\ensuremath{^{\ddagger}}}
\newcommand{\spavlaSpatialZS}{}
\newcommand{\spavlaSpatialPending}{\textsuperscript{?}}

\newcommand{\spavlaSpatialVLAProtocol}{\spavlaSpatialPending}
\newcommand{\spavlaMagmaProtocol}{\spavlaSpatialPending}
\newcommand{\spavlaOursProtocol}{\spavlaSpatialPending}

\captionsetup{
  justification=raggedright,
  singlelinecheck=false,
  margin=0pt,
  font=normalsize,
  skip=3pt
}

\normalfont
\fontsize{7}{7.6}\selectfont
\setlength{\tabcolsep}{1.3pt}
\renewcommand{\arraystretch}{0.95}
\setlength{\aboverulesep}{1.2pt}
\setlength{\belowrulesep}{1.2pt}
\setlength{\cmidrulesep}{0.5pt}
\setlength{\cmidrulekern}{1.2pt}

\setlength{\spavlaheaderoffset}{%
  \dimexpr\aboverulesep+\cmidrulewidth+\belowrulesep\relax
}
\setlength{\spavlaheaderoffset}{0.5\spavlaheaderoffset}

\newcommand{\spavlaunderstandingrows}{%
\toprule

& \multicolumn{10}{c}{\textbf{Spatial understanding}}
& \multicolumn{2}{c}{\textbf{General understanding}} \\

\cmidrule(lr){2-11}
\cmidrule(l){12-13}

Model
& CV-Bench & BLINK & MMSI & MindCube
& ViewSpatial & EmbSpatial & SAT & SPAR-Bench
& SPBench-SI & SPBench-MV & MMMU & MMBench \\

\midrule
\multicolumn{13}{@{}l}{\textit{Vision--language models}} \\

Qwen3-VL-4B~\citep{qwen3vl}
& 86.2 & 61.9 & 27.8 & 23.2
& 39.1 & \textbf{79.4} & 69.7 & 35.8
& 50.6 & 64.2 & 49.9 & \underline{83.5} \\

SenseNova-SI-1.1-8B~\citep{sensenova_si}
& 81.6 & \underline{63.3} & \underline{43.6} & \underline{85.4}
& 54.5 & 71.7 & 69.7 & 46.0
& \underline{62.8} & 73.4 & 50.4 & \textbf{84.4} \\

VG-LLM-4B~\citep{zheng2025vgllm}
& 80.9 & 44.5 & 28.9 & 36.3
& 44.2 & 67.6 & 58.7 & 69.7
& 49.7 & 59.4 & 43.4 & 75.3 \\

SpatialStack-5B~\citep{zhang2026spatialstack}
& 85.9 & 58.2 & 28.4 & 37.5
& 51.0 & 77.4 & \underline{72.3} & 68.7
& 59.8 & \underline{75.8} & \textbf{55.0} & 83.4 \\

RynnBrain1.1-2B~\citep{rynnbrain11}
& \underline{86.7} & 54.4 & 41.2 & 55.9
& \underline{57.6} & 75.7 & 69.7 & 49.7
& 57.8 & \textbf{78.1} & 44.8 & 80.7 \\

SpatialEvo-3B~\citep{spatialevo}
& 76.3 & 47.7 & 25.0 & 46.6
& 41.6 & 63.0 & 65.0 & 36.6
& 43.1 & 55.7 & 46.2 & 78.2 \\

\midrule
\multicolumn{13}{@{}l}{\textit{Vision--language--action models}} \\

Magma-8B~\citep{magma}
& 59.4 & 39.5 & 25.9 & 36.2
& 35.3 & 61.6 & 56.0 & 24.1
& 36.1 & 35.4 & 35.8 & 70.1 \\

$\pi_{0.5}^{\dagger}$~\citep{intelligence2025pi05}
& 47.8 & 37.0 & 26.5 & 38.9
& 33.0 & 26.0 & 51.3 & 38.7
& 35.0 & 24.9 & 25.0 & 33.1 \\

InstructVLA$^{\dagger}$~\citep{instructvla}
& 55.6 & 39.6 & 31.7 & 45.0
& 39.7 & 54.1 & 56.0 & 53.6
& 41.3 & 46.3 & 39.1 & 64.2 \\

InternVLA-M1$^{\dagger}$~\citep{chen2025internvla}
& 83.1 & 44.2 & 31.3 & 70.5
& 41.4 & 66.3 & 72.0 & \underline{74.8}
& 53.2 & 56.2 & 35.9 & 64.5 \\

\midrule

\textbf{SpaVLA (Ours)}
& \textbf{88.3} & \textbf{63.5} & \textbf{48.6} & \textbf{95.1}
& \textbf{58.4} & \underline{79.1} & \textbf{72.7} & \textbf{87.2}
& \textbf{65.1} & 65.1 & \underline{50.9} & 81.2 \\

\bottomrule
}

\newcommand{\spavlamanipulationrows}{%
\toprule

& \multicolumn{8}{c}{\textbf{Google Robot}}
& \multicolumn{5}{c}{\textbf{WidowX Robot}}
& \multicolumn{3}{c}{\textbf{SimplerEnv-Spatial}} \\

\cmidrule(lr){2-9}
\cmidrule(lr){10-14}
\cmidrule(l){15-17}

\spavlaheadspan{Model}
& \multicolumn{2}{c}{Pick}
& \multicolumn{2}{c}{Move}
& \multicolumn{2}{c}{Open/Close}
& \multicolumn{2}{c}{%
    \multirow[c]{2}{*}{\textbf{Avg.}}%
  }
& Put
& Put
& Stack
& Put
& \multirow[c]{2}{*}{\textbf{Avg.}}
& \spavlaheadspan{%
    \shortstack[c]{\strut Spatial\\[-3pt]\strut Referring}%
  }
& \spavlaheadspan{%
    \shortstack[c]{\strut Spatial\\[-3pt]\strut Reasoning}%
  }
& \spavlaheadspan{\textbf{Avg.}} \\

& \multicolumn{2}{c}{Coke Can}
& \multicolumn{2}{c}{Near}
& \multicolumn{2}{c}{Drawer}
& \multicolumn{2}{c}{}
& Spoon
& Carrot
& Block
& Eggplant
& & & & \\

\cmidrule(lr){2-3}
\cmidrule(lr){4-5}
\cmidrule(lr){6-7}
\cmidrule(lr){8-9}
\cmidrule(lr){10-14}

& VM & VA
& VM & VA
& VM & VA
& VM & VA
& \multicolumn{5}{c}{VM}
& & & \\

\midrule

OpenVLA-7B~\citep{kim2025openvla}
& 18.0 & 60.8 & 56.3 & 67.7
& \textbf{63.0} & 28.8 & 45.8 & 52.4
& 4.2 & 0.0 & 0.0 & 12.5 & 4.2
& 20.0 & 18.8 & 19.4 \\

SpatialVLA-4B~\citep{qu2025spatialvla}
& 81.0 & \textbf{89.5}
& 69.6 & \underline{71.7}
& \underline{59.3} & 36.2 & 70.0 & 65.8
& 20.8 & 20.8 & 25.0 & 70.8 & 34.3
& 21.2 & 19.0 & 20.1 \\

Magma-8B~\citep{magma}
& 83.7 & 68.8 & 65.4 & 65.7
& 56.0 & \underline{53.4} & 68.4 & 62.6
& 37.5 & 31.0 & 12.7 & 60.5 & 35.4
& 18.5 & 19.6 & 19.1 \\

$\pi_{0.5}$~\citep{intelligence2025pi05}
& 67.7 & 64.4 & 80.8 & 67.0
& 56.5 & 24.9 & 68.3 & 52.1
& 49.3 & \textbf{64.7} & \underline{44.7}
& 69.7 & 57.1
& 21.2 & 26.8 & 24.0\spavlaSpatialFT \\

\midrule

InstructVLA$^{\dagger}$~\citep{instructvla}
& 67.7 & 68.2 & 56.7 & 60.3
& 23.6 & 36.5 & 49.3 & 55.0
& 40.3 & 44.4 & 13.9 & 76.4 & 43.8
& 27.6 & 28.2 & 27.9\spavlaSpatialFT \\

InternVLA-M1$^{\dagger}$~\citep{chen2025internvla}
& \textbf{97.0} & 79.4
& \underline{93.3} & 59.3
& 57.4 & \textbf{59.3}
& \underline{82.6} & \underline{66.0}
& \underline{72.9} & \underline{60.4}
& 43.8 & \textbf{91.7} & \underline{67.2}
& \underline{38.1} & \underline{36.4}
& \underline{37.3}\spavlaSpatialFT \\

\midrule

\textbf{SpaVLA (Ours)}
& \underline{93.9} & \underline{87.4}
& \textbf{96.9} & \textbf{87.2}
& 58.5 & 50.8
& \textbf{83.1} & \textbf{75.1}
& \textbf{75.0} & 54.2 & \textbf{60.4}
& \underline{85.4} & \textbf{68.8}
& \textbf{68.3} & \textbf{62.9}
& \textbf{65.6}\spavlaSpatialFT \\

\bottomrule
}

\sbox{\spavlatabonebox}{%
  \begin{tabular}{@{}l*{12}{c}@{}}
    \spavlaunderstandingrows
  \end{tabular}%
}

\sbox{\spavlatabtwobox}{%
  \begin{tabular}{@{}l*{16}{c}@{}}
    \spavlamanipulationrows
  \end{tabular}%
}

\setlength{\spavlacommonwidth}{\wd\spavlatabonebox}

\ifdim\wd\spavlatabtwobox>\spavlacommonwidth
  \setlength{\spavlacommonwidth}{\wd\spavlatabtwobox}
\fi

\ifdim\spavlacommonwidth<\linewidth
  \setlength{\spavlacommonwidth}{\linewidth}
\fi

\caption{
  \textbf{Spatial and general multimodal understanding.}
  $^{\dagger}$ denotes baseline models adapted using our training data and recipe.
}
\label{tab:main_understanding}

\noindent\resizebox{\linewidth}{!}{%
  \begin{tabular*}{\spavlacommonwidth}
    {@{\extracolsep{\fill}}l*{12}{c}@{}}
    \spavlaunderstandingrows
  \end{tabular*}%
}\par

\vspace{5pt}

\caption{
  \textbf{Robotic manipulation.}
  $^{\dagger}$ denotes baselines adapted using our training data
  and recipe. For SimplerEnv-Spatial, $^{\ddagger}$ on \textbf{Avg.}
  denotes checkpoints we fine-tuned on robot demonstrations, and
  unmarked results use released checkpoints; no model is trained on
  SimplerEnv-Spatial tasks.
}
\label{tab:main_manipulation}

\noindent\resizebox{\linewidth}{!}{%
  \begin{tabular*}{\spavlacommonwidth}
    {@{\extracolsep{\fill}}l*{16}{c}@{}}
    \spavlamanipulationrows
  \end{tabular*}%
}\par

\end{table*}

\subsection{Spatial Understanding and Manipulation}
\label{sec:main_results}

We evaluate spatial and general understanding on the benchmarks
in Table~\ref{tab:main_understanding}, and manipulation on
SimplerEnv and SimplerEnv-Spatial in
Table~\ref{tab:main_manipulation}.
The comparisons include the original Qwen3-VL-4B backbone,
spatially enhanced VLMs, and VLA baselines.
VLMs use shared question sets and scoring functions with model-specific preprocessing and chat templates.
Locally adapted baselines are marked in the tables; on SimplerEnv-Spatial, fine-tuned checkpoints are distinguished from released ones.

\paragraph{Spatial and general understanding.}
SpaVLA achieves 48.6\% on MMSI and 95.1\% on MindCube,
compared with 27.8\% and 23.2\% for the original Qwen3-VL backbone,
together with 88.3\% on CV-Bench, 87.2\% on SPAR-Bench, 63.5\% on BLINK,
and 58.4\% on ViewSpatial.
Across the ten spatial benchmarks, SpaVLA ranks first on eight,
surpassing both specialized spatial VLMs up to 8B parameters and all
compared VLAs, while remaining close to the backbone on EmbSpatial
(79.1\% versus 79.4\%).
It also preserves general multimodal understanding on MMMU
(50.9\% versus 49.9\% for the backbone) and MMBench (81.2\% versus 83.5\%).

\paragraph{Robotic manipulation.}

On standard SimplerEnv tasks, SpaVLA achieves average success rates
of 83.1\% under Visual Matching and 75.1\% under Variant Aggregation
on Google Robot, together with 68.8\% on WidowX.
These results show strong standard manipulation performance alongside
the understanding capabilities evaluated above.
However, spatial question answering and standard task completion
do not by themselves establish whether a policy follows spatial
constraints during execution.
We therefore evaluate SimplerEnv-Spatial, where success requires
acting on the target or destination specified by a spatial relation.
SpaVLA achieves 68.3\% on Spatial Referring and 62.9\% on Spatial
Reasoning, reaching 65.6\% overall and surpassing the strongest adapted
baseline, InternVLA-M1 (37.3\%), by 28.3 percentage points.
These results complement the understanding benchmarks by evaluating
whether spatial requirements are satisfied through physical actions.

\subsection{Real-World Generalization}
\label{sec:realworld}

\begin{figure*}[t]
\centering
\includegraphics[width=\textwidth]{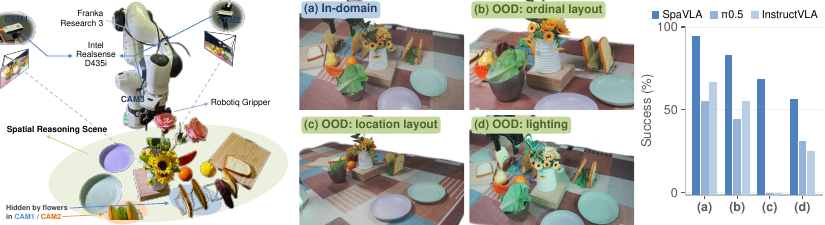}
\caption{\textbf{Real-world evaluation.}
\emph{Left:} a Franka Research~3 with a Robotiq gripper and three Intel RealSense D435i cameras, two external
(CAM1, CAM2) and one on the wrist (CAM3); flowers partially occlude the external views.
\emph{Middle:} the in-domain task (a) and three out-of-distribution variants: rearranged bread slices (b),
relocated plates (c) and changed lighting (d).
\emph{Right:} success rates of SpaVLA, $\pi_{0.5}$ and InstructVLA over 18 trials in (a) and (b) and 16 trials in
(c) and (d).}
\label{fig:realworld}
\end{figure*}

We compare SpaVLA with $\pi_{0.5}$ and InstructVLA on the
three-camera Franka Research~3 setup in Figure~\ref{fig:realworld}.
All models are trained on 1.2 hours of real-robot data
(Appendix~\ref{app:real_world}).
SpaVLA achieves 94.4\% in-domain success, versus 55.6\% and 66.7\% for the baselines, and we evaluate three scene variations.

For spatial reference generalization, bread slices are rearranged
while flowers partially occlude external views.
The requested left-to-right ordinal is defined over the physical
arrangement in the robot's reference frame, rather than
within each camera image.
SpaVLA achieves 83.3\% success, versus 44.4\% for
$\pi_{0.5}$ and 55.6\% for InstructVLA.
This supports its ability to resolve ordinal references in new
layouts from partial observations, rather than merely grasping
an arbitrary slice.

For location generalization, plates are displaced by
more than 20\,cm from their training positions.
The instruction still specifies the plate nearer to the robot,
requiring both relative destination selection and placement at
a new physical location.
SpaVLA achieves 68.8\% success, whereas both baselines score 0.0\%.
This contrast highlights generalization beyond familiar placement
endpoints: the spatial criterion remains unchanged, but its
execution must adapt to the current scene.

Under varied lighting, SpaVLA achieves 56.3\% success, nearly
doubling $\pi_{0.5}$ (31.3\%) and more than doubling InstructVLA
(25.0\%), maintaining a clear lead across all four real-world settings.

\subsection{Ablation Studies}
\label{sec:ablations}

We test how 3D geometry supports spatial understanding and control, how supervision and training shape these capabilities, and how explicit spatial answers guide action selection.

\paragraph{Geometric representations.}
At matched Stage~1 training budgets, adding geometry increases
mean accuracy across 11 spatial benchmarks from 63.6\% to 66.1\%
(Appendix Table~\ref{tab:app_geometry_full}), with gains on MMSI
(37.8\% to 43.8\%) and MindCube (84.2\% to 93.2\%; Table~\ref{tab:ablations}(a)).
Consistent gains hold in the final 20k policy, where removing geometry
lowers Google Robot VM (83.1\% to 80.1\%), SimplerEnv-Spatial
(65.6\% to 64.7\%), and MMSI (48.6\% to 44.2\%).
Full results and checkpoint comparisons appear in Appendix
Tables~\ref{tab:app_geometry_policy} and~\ref{tab:app_geometry_full};
Appendix Table~\ref{tab:geometry_intervention} further disables each
geometric pathway at inference.

\par\addvspace{6pt}
\noindent
\begin{minipage}[t]{0.5\linewidth}
\vspace{0pt}
\captionsetup{font=footnotesize}
\captionof{table}{\textbf{Ablations (\%).}
Comparisons are within blocks: (b) compares training recipes,
(c) uses 4k updates, and (d) uses the final 20k configuration.
$^{*}$Direct-action inference on SimplerEnv-Spatial.
$^{\ddagger}$Final 20k policy.}
\label{tab:ablations}
\fontsize{7}{7.6}\selectfont
\setlength{\tabcolsep}{1.3pt}
\renewcommand{\arraystretch}{1.46}
\setlength{\aboverulesep}{1.2pt}
\setlength{\belowrulesep}{1.2pt}
\setlength{\cmidrulesep}{0.5pt}
\setlength{\cmidrulekern}{1.2pt}
\begin{tabular*}{\linewidth}{@{\extracolsep{\fill}}l*{5}{c}@{}}
\toprule
 & \multicolumn{3}{c}{\textbf{Manipulation}} & \multicolumn{2}{c}{\textbf{Understanding}} \\
\cmidrule(lr){2-4}\cmidrule(lr){5-6}
 & VM & VA & Spatial & MMSI & MindCube \\
\midrule
\multicolumn{6}{@{}l}{\textit{(a) Geometry, Stage 1 and final policy}} \\
w/o geometry & -- & -- & -- & 37.8 & 84.2 \\
w/ geometry & -- & -- & -- & \textbf{43.8} & \textbf{93.2} \\
w/o geometry$^{\ddagger}$ & 80.1 & 74.2 & 64.7 & 44.2 & 93.8 \\
w/ geometry$^{\ddagger}$ & \textbf{83.1} & \textbf{75.1} & \textbf{65.6} & \textbf{48.6} & \textbf{95.1} \\
\midrule
\multicolumn{6}{@{}l}{\textit{(b) Spatial supervision}} \\
Robot-only & 80.6 & 72.9 & 30.7$^{*}$ & 26.0 & 37.1 \\
w/o Spatial QA & 78.5 & 72.4 & 43.6$^{*}$ & 47.9 & 94.9 \\
Full & \textbf{83.1} & \textbf{75.1} & \textbf{65.6} & \textbf{48.6} & \textbf{95.1} \\
\midrule
\multicolumn{6}{@{}l}{\textit{(c) Training schedule}} \\
Direct full & 63.4 & 63.3 & \textbf{46.0} & 44.4 & 94.4 \\
LoRA to full & \textbf{69.1} & \textbf{66.6} & 43.5 & \textbf{46.0} & \textbf{94.6} \\
\midrule
\multicolumn{6}{@{}l}{\textit{(d) Final configuration, 20k}} \\
Full & \textbf{83.1} & \textbf{75.1} & \textbf{65.6} & \textbf{48.6} & \textbf{95.1} \\
w/o answer & 76.6 & 73.7 & 58.4 & 48.5 & 94.9 \\
Direct joint 20k & 61.7 & 46.2 & 33.2 & 47.7 & 93.7 \\
Direct joint 40k & 72.7 & 57.6 & 35.8 & 46.6 & 93.1 \\
Direct joint 60k & 66.1 & 48.8 & 35.4 & 46.1 & 94.3 \\
\bottomrule
\end{tabular*}
\end{minipage}\hfill
\begin{minipage}[t]{0.475\linewidth}
\vspace{0pt}
\centering
\captionsetup{font=footnotesize}
\includegraphics[width=\linewidth]{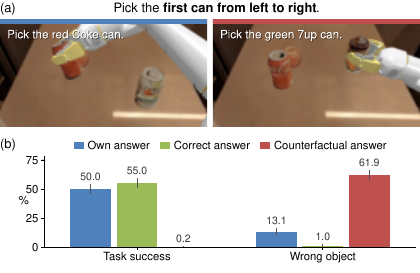}
\captionof{figure}{\textbf{Spatial answers guide target selection.}
First-frame answer interventions on a fixed 4k checkpoint
(504 paired episodes per condition; error bars denote 95\% CIs).}
\label{fig:answer_intervention}

\vspace{6pt}
\captionsetup{justification=raggedright, singlelinecheck=false, skip=3pt}
\captionof{table}{\textbf{Spatial-answer conditioning at inference (\%).}
Same final 20k checkpoint and 1,440 SimplerEnv-Spatial episodes,
without retraining. The two answer-based strategies use identical
generated answer text.}
\label{tab:answer_interface}
\fontsize{7}{7.6}\selectfont
\setlength{\tabcolsep}{1.3pt}
\renewcommand{\arraystretch}{1.15}
\setlength{\aboverulesep}{1.2pt}
\setlength{\belowrulesep}{1.2pt}
\begin{tabular*}{\linewidth}{@{\extracolsep{\fill}}lccc@{}}
\toprule
Inference strategy & SRef & SRsn & \textbf{Avg.} \\
\midrule
Original instruction
& 46.8 & 50.7 & 48.8 \\
Answer as instruction
& 63.6 & 59.9 & 61.7 \\
\textbf{Answer-conditioned control (SpaVLA)}
& \textbf{68.3} & \textbf{62.9} & \textbf{65.6} \\
\bottomrule
\end{tabular*}
\end{minipage}
\par

\paragraph{Spatial supervision.}
Table~\ref{tab:ablations}(b) compares co-training recipes with and
without Spatial QA.
In its trained direct instruction-to-action mode, the variant without
Spatial QA achieves 43.6\% on SimplerEnv-Spatial, versus SpaVLA's 65.6\%
on the same task configurations, despite similar MMSI accuracy
(47.9\% versus 48.6\%).
Robot-only reaches 80.6\% on Google Robot VM but only 30.7\% on
SimplerEnv-Spatial.
Strong spatial QA or standard manipulation performance alone thus
does not establish spatial instruction following.
We distinguish this co-training recipe comparison from the matched
ablations that isolate geometric inputs and answer conditioning.

\paragraph{Training schedule.}
Starting from the same action-adapted checkpoint and using
identical data, we compare direct full fine-tuning with 400 LoRA
co-training updates followed by 3,600 full-VLM updates
(Table~\ref{tab:ablations}(c)).
At the same total budget of 4k updates, the short LoRA phase
improves Google Robot VM from 63.4\% to 69.1\% and VA from
63.3\% to 66.6\%, while also retaining higher MMSI (46.0\% versus
44.4\%) and MindCube (94.6\% versus 94.4\%).
Thus, a short LoRA phase benefits standard manipulation while
preserving the spatial understanding acquired in earlier stages.

\paragraph{Progressive training versus joint training from the outset.}
We train the full model jointly from the original Qwen3-VL-4B, with
newly initialized geometry-fusion and action modules. This bypasses
Stages~1 and~2 and uses the final-stage data, batch size, objectives,
and inference protocol (Table~\ref{tab:ablations}(d)).
Extending direct joint training does not close the manipulation gap.
At 20k updates, direct training achieves 61.7\% on VM, 46.2\% on VA,
and 33.2\% on SimplerEnv-Spatial, compared with SpaVLA's 83.1\%,
75.1\%, and 65.6\%, respectively.
From 40k to 60k updates, VM decreases from 72.7\% to 66.1\% and VA
from 57.6\% to 48.8\%, while SimplerEnv-Spatial stays near 35\%
(35.8\% and 35.4\%).
All three remain substantially below the progressive model.
SpaVLA also retains higher MMSI and MindCube scores in these
comparisons, and Stage~1 alone raises MMSI from 27.8\% to 43.8\%
and MindCube from 23.2\% to 93.2\% (Tables~\ref{tab:main_understanding}
and~\ref{tab:ablations}(a)). These results support the progressive recipe for
connecting spatial understanding to reliable manipulation;
Appendix~\ref{app:final_ablations} reports all update counts.

\paragraph{Spatial-answer conditioning.}

To separate answer access from QA supervision, we retrain the final
20k configuration with QA supervision but answer tokens masked from
the action expert. This lowers SimplerEnv-Spatial from 65.6\% to
58.4\% and VM from 83.1\% to 76.6\%, while MMSI and MindCube change
little (Table~\ref{tab:ablations}(d); Appendix~\ref{app:final_ablations}).

At inference, we compare using a spatial answer as an ordinary
instruction with SpaVLA's native answer-conditioning interface
(Table~\ref{tab:answer_interface}).
With the same final 20k checkpoint, direct control from the original
instruction achieves 48.8\% success; substituting the generated
answer as the instruction raises this to 61.7\%.
SpaVLA retains both the instruction and answer in the completed
question--answer context and reaches 65.6\% using identical generated
answer text. The 3.9-point advantage is positive in all three seeds.
These results support the native conditioning interface beyond using
the answer as a replacement instruction under our evaluated
settings. Appendix~\ref{app:answer_interface} details paired outcomes and action sampling.

Finally, changing answer content tests its role in target selection.
At a fixed 4k checkpoint, we replace the first-frame answer with a
validated correct or counterfactual answer while keeping scenes,
instructions, and seeds fixed (504 paired episodes across seven
tasks and three seeds; Figure~\ref{fig:answer_intervention}).
Correct answers raise success from 50.0\% to 55.0\%
(McNemar's test, $p=0.001$).
Counterfactual answers reduce true-target success to 0.2\% and
redirect manipulation to the named alternative in 61.9\% of episodes,
compared with 13.1\% non-target manipulation under the model's
own answers.
Appendix~\ref{app:intervention_breakdown} provides the per-task
diagnostic breakdown.
Failure analysis of the final checkpoint shows the same link: in 35 of
the 37 failed episodes with an incorrect answer, the robot interacts
with the object named by that answer
(Appendix~\ref{app:failure_analysis}).
These comparisons support a functional role for spatial answers
in control: exposing them to the action expert benefits manipulation,
and changing their content influences target selection.

\subsection{SpaVLA as a System~1 Executor}
\label{sec:agent_loop}

We evaluate SpaVLA as the System~1 executor of GPT-6 Astra,
a System~2 planner.
GPT-6 selects and revises task-level instructions at execution events.
SpaVLA resolves local spatial references and generates actions from
current observations. It produces one spatial answer per instruction,
retaining it for action conditioning without returning it to GPT-6.
We compare success and recorded episode runtime on the same 104
configurations across four multi-step suites, with low reasoning
effort for GPT-6. Success requires all goal relations to hold at termination.

\paragraph{Execution under a shared planner.}
Table~\ref{tab:agent_loop} first compares four VLA executors under the same GPT-6 planning
configuration, observation schedule, instruction budget, and
inter-instruction arm resets.
The checkpoints receive no additional training for these tasks
and retain their native inference settings.
SpaVLA achieves the highest success across all four suites, with a
69.0\% macro-average versus 37.0\% for InternVLA-M1, showing that task planning directly relies on capable local grounding and execution.

\newsavebox\spavlaSysTab
\newsavebox\spavlaSysCap
\newsavebox\spavlaSysTask
\newlength\spavlaSysFrameH
\newlength\spavlaSysFigW
\newcommand\spavlaSysFont{\sffamily\fontsize{6.5}{7.6}\selectfont}
\newcommand\spavlaSysRow[3]{%
  \noindent\parbox[c]{2\spavlaSysFrameH}{#1}\hfill
  \parbox[c]{\dimexpr\spavlaSysFigW-2\spavlaSysFrameH-5pt\relax}{\raggedright\spavlaSysFont
    \textbf{GPT-6:}~#2\par\textbf{\color{darkcontrarycolor}SpaVLA:}~#3}\par}
\begin{table}[t]
\captionsetup{
  justification=raggedright,
  singlelinecheck=false,
  margin=0pt,
  font=footnotesize,
  skip=3pt
}
\setlength{\spavlaSysFigW}{0.49\textwidth}
\sbox\spavlaSysTab{\begin{minipage}[t]{0.48\textwidth}\vspace{0pt}
\caption{\textbf{System~1 execution with GPT-6.}
All systems use GPT-6 Astra with low reasoning effort
on 104 shared configurations (24, 16, 32, and 32 per suite).
VLA rows use GPT-6 as the planner.
Success rates are in \%; \textbf{Avg.} weights suites equally.
Wall time averages all attempts, including failures; timing protocols follow Appendix~\ref{app:agent_loop_protocol}.}
\label{tab:agent_loop}
\label{tab:astra_direct}
\fontsize{7}{7.6}\selectfont
\setlength{\tabcolsep}{1pt}
\renewcommand{\arraystretch}{1.05}
\setlength{\aboverulesep}{1.2pt}
\setlength{\belowrulesep}{1.2pt}
\noindent
\begin{tabular*}{\linewidth}{@{\extracolsep{\fill}}lcccccc@{}}
\toprule
Controller
& \shortstack{Spatial\\tidy}
& \shortstack{Spatial\\drawer}
& \shortstack{Named,\\lying}
& \shortstack{Named,\\upright}
& \shortstack{\textbf{Avg.}\\(\%) $\uparrow$}
& \shortstack{Wall time\\(s) $\downarrow$} \\
\midrule
GPT-6 direct
& 12.5 & 0.0 & 15.6 & 6.3 & 8.6 & 1202.1 \\
\shortstack[l]{GPT-6 direct\\+ robot-info}
& 45.8 & 0.0 & 28.1 & 12.5 & 21.6 & 1294.9 \\
\midrule
$\pi_{0.5}$
& 4.2 & 56.3 & 12.5 & 12.5 & 21.4 & 154.1 \\
InstructVLA
& 41.7 & 37.5 & 18.8 & 9.4 & 26.8 & 185.3 \\
InternVLA-M1
& 66.7 & 37.5 & 25.0 & 18.8 & 37.0 & 121.7 \\
\textbf{SpaVLA}
& \textbf{79.2} & \textbf{68.8}
& \textbf{68.8} & \textbf{59.4}
& \textbf{69.0} & \textbf{120.1} \\
\bottomrule
\end{tabular*}
\end{minipage}}
\sbox\spavlaSysCap{\begin{minipage}[t]{\spavlaSysFigW}
\captionof{figure}{\textbf{GPT-6 plans, SpaVLA executes} (spatial tidy).}
\label{fig:system1}
\end{minipage}}
\sbox\spavlaSysTask{\parbox[t]{\spavlaSysFigW}{\vspace{0pt}\raggedright\spavlaSysFont
  \textbf{Task:} The drink farthest from the Pepsi can goes next to the sponge;
  put the other two drinks next to the apple.}}
\setlength{\spavlaSysFrameH}{\dimexpr(\ht\spavlaSysTab+\dp\spavlaSysTab
  -\ht\spavlaSysTask-\dp\spavlaSysTask-\ht\spavlaSysCap-\dp\spavlaSysCap-12pt)/3\relax}
\noindent
\begin{minipage}[t]{\spavlaSysFigW}\vspace{0pt}
\usebox\spavlaSysTask\par\vspace{3pt}
\spavlaSysRow{\includegraphics[height=\spavlaSysFrameH]{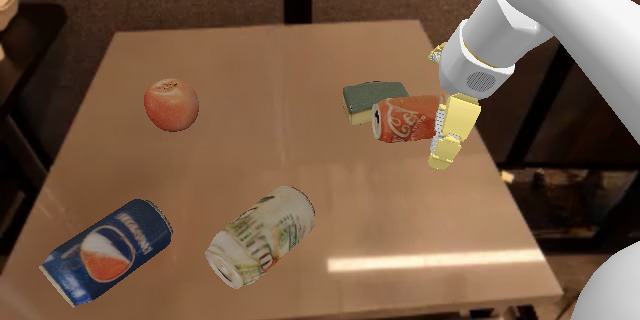}}{Move the first can from right to left among the red Coke can and green 7up can near the sponge.}{Move the red Coke can near the sponge.}\vspace{2pt}
\spavlaSysRow{\includegraphics[height=\spavlaSysFrameH]{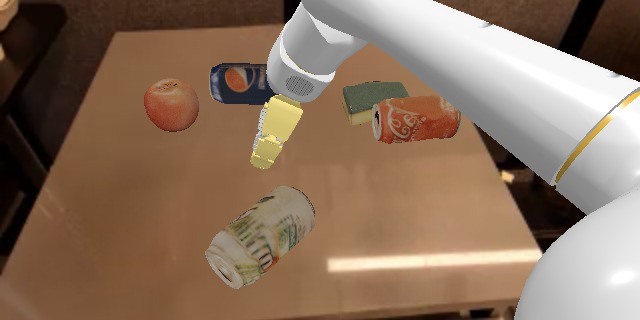}}{Move the first can from left to right among the blue Pepsi can and green 7up can near the apple.}{Move the blue Pepsi can near the apple.}\vspace{2pt}
\spavlaSysRow{\includegraphics[height=\spavlaSysFrameH]{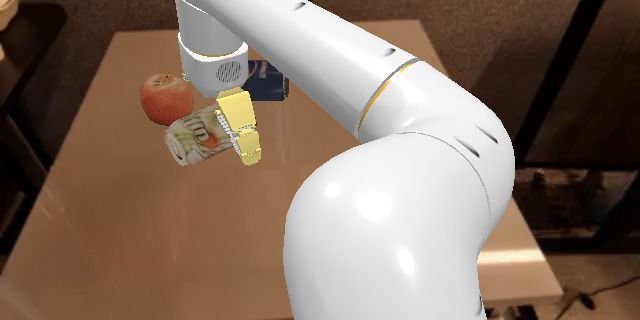}}{Move the green 7up can near the apple.}{Move the green 7up can near the apple.}\vspace{3pt}
\usebox\spavlaSysCap
\end{minipage}\hfill
\usebox\spavlaSysTab
\end{table}

\paragraph{Delegated execution versus direct control.}
Direct GPT-6 generates end-effector actions on the same configurations
with a 960-step budget, achieving an 8.6\% macro-average.
Adding finger opening, closing direction, and manipulation guidance
raises this to 21.6\%; this \emph{robot-info} condition supplies
no object coordinates, object dimensions, or target waypoints.
GPT-6+SpaVLA exceeds this stronger direct controller by 47.4
percentage points and leads in every suite, including 68.8\%
on spatial drawer tasks where both direct controllers fail.

\paragraph{Execution cost.}
Across all 104 attempts, GPT-6+SpaVLA averages 120.1\,s per episode,
similar to InternVLA-M1's 121.7\,s despite substantially higher success.
Its recorded mean wall time is 90.7\% lower than robot-info direct
control (1294.9\,s).
For SpaVLA, non-cached planner requests account for 57.1\,s per
episode; the remaining 63.0\,s includes executor serving, simulation,
and other overhead. Detailed runtime breakdowns and serving protocols
appear in Appendices~\ref{app:agent_loop_results}
and~\ref{app:agent_loop_protocol}.
Together, higher task success and lower recorded system runtime support
SpaVLA's System~1 execution role, complementing the internal conditioning evidence in Q3.

\section{Conclusion}
\label{sec:conclusion}

We presented \textbf{SpaVLA}, which integrates 3D geometric features
with visual--semantic representations and conditions action
generation on explicit spatial answers.
Progressive training connects spatial understanding with robotic
control, supported by the \textbf{ManiSpatial-565K} dataset.
We also introduced \textbf{SimplerEnv-Spatial} to evaluate
spatially constrained manipulation.
Experiments demonstrate strong 3D spatial understanding, leading
manipulation performance across standard and spatially constrained
benchmarks, and generalization to new real-world layouts, while answer
interventions show that spatial answers actively steer target selection.
Under a shared System~2 planner, SpaVLA is also the most effective
System~1 executor among the compared VLAs on multi-step manipulation.

\bibliography{main}
\bibliographystyle{unsrt}

\clearpage

\appendix

\section*{Appendix}

\definecolor{spavlaPromptBg}{HTML}{F0F5F4}
\definecolor{spavlaPromptAccent}{HTML}{276A65}
\newcounter{spavlaprompt}
\newcommand{\spavlapromptbox}[2]{%
  \par\addvspace{7pt}%
  \refstepcounter{spavlaprompt}%
  \noindent\begingroup
  \setlength{\fboxsep}{7pt}%
  \colorbox{spavlaPromptBg}{%
    \begin{minipage}{\dimexpr\linewidth-2\fboxsep\relax}
      \setlength{\parindent}{0pt}%
      \setlength{\parskip}{0pt}%
      {\fontsize{9}{11}\selectfont\sffamily\bfseries
       \color{spavlaPromptAccent}Prompt~\thespavlaprompt\enspace #1\par}%
      \vspace{3pt}%
      {\fontsize{9}{11}\selectfont #2\par}%
    \end{minipage}%
  }%
  \endgroup\par\addvspace{7pt}%
}

\noindent The appendix presents additional results
(Section~\ref{sec:additional_results}), data construction and annotation
prompts (Section~\ref{sec:supp data pipeline}), implementation and training
(Section~\ref{sec:supp implementation}), evaluation protocols and GPT-6
prompts (Section~\ref{app:evaluation}), real-world experiments
(Section~\ref{app:real_world}), and limitations
(Section~\ref{sec:limitations}).

\section{Additional Results}
\label{sec:additional_results}

\subsection{Additional Benchmark Evaluation}
\label{app:libero}

We additionally evaluate SpaVLA on the four LIBERO
suites~\citep{liu2023libero}.
Baseline results are taken from the corresponding papers,
with $\pi_{0.5}$ scores from the official OpenPI release.\footnote{
\url{https://github.com/Physical-Intelligence/openpi/blob/main/examples/libero/README.md}}
As shown in Table~\ref{tab:app_libero}, SpaVLA achieves
98.6\% average success, exceeding the reported results of
OpenVLA-OFT and $\pi_{0.5}$ by 1.5 and 1.7 percentage points,
respectively.

\begin{table}[ht]
\centering
\caption{\textbf{Success rates (\%) on LIBERO.}
SpaVLA is evaluated over 500 episodes per suite.
\textbf{Avg.} denotes the reported four-suite mean.
Best results are bold.}
\label{tab:app_libero}
\begingroup
\small
\setlength{\tabcolsep}{4pt}
\renewcommand{\arraystretch}{1.08}
\begin{tabular*}{\linewidth}{@{\extracolsep{\fill}}lccccc@{}}
\toprule
Model & Spatial & Object & Goal & Long & \textbf{Avg.} \\
\midrule
OpenVLA~\citep{kim2025openvla}
& 84.7 & 88.4 & 79.2 & 53.7 & 76.5 \\
SpatialVLA~\citep{qu2025spatialvla}
& 88.2 & 89.9 & 78.6 & 55.5 & 78.1 \\
InstructVLA~\citep{instructvla}
& 97.3 & 99.6 & 96.5 & 89.8 & 95.8 \\
InternVLA-M1~\citep{chen2025internvla}
& 98.0 & 99.0 & 93.8 & 92.6 & 95.9 \\
$\pi_{0.5}$~\citep{intelligence2025pi05}
& \textbf{98.8} & 98.2 & 98.0 & 92.4 & 96.9 \\
OpenVLA-OFT~\citep{kim2025fine}
& 97.6 & 98.4 & 97.9 & 94.5 & 97.1 \\
\midrule
\textbf{SpaVLA}
& 98.6 & \textbf{100.0} & \textbf{99.2}
& \textbf{96.6} & \textbf{98.6} \\
\bottomrule
\end{tabular*}
\endgroup
\end{table}

\subsection{Final-Configuration Ablations}
\label{app:final_ablations}

The geometry and answer-conditioning variants share the full model's Stage-2 initialization, training-data schedule, global batch size of 768, and 20k final-stage updates.

\paragraph{Geometric inputs.}
We remove both VLM-side geometric fusion/DeepStack inputs and the VGGT branch of the scene resampler, retaining the full model's inference protocol.

\begin{table}[ht]
\centering
\small
\setlength{\tabcolsep}{4pt}
\caption{\textbf{Geometric inputs.} Scores are percentages. VM = Visual Matching; VA = Variant Aggregation. The geometry ablation and its control use the same evaluation setting.}
\label{tab:app_geometry_policy}
\resizebox{\linewidth}{!}{%
\begin{tabular}{@{}lcccccc@{}}
\toprule
Model & Google Robot VM & Google Robot VA & SimplerEnv-Spatial & MMSI & MindCube & SPAR \\
\midrule
SpaVLA & 83.1 & 75.1 & 65.6 & 48.6 & 95.1 & 87.2 \\
Without geometric inputs & 80.1 & 74.2 & 64.7 & 44.2 & 93.8 & 82.5 \\
\bottomrule
\end{tabular}}
\end{table}

Removing geometry decreases Visual Matching, Variant Aggregation, and SimplerEnv-Spatial by 3.0, 0.9, and 0.9 points, respectively. It also reduces MMSI by 4.4 points, MindCube by 1.3 points, and SPAR by 4.7 points. This complements the Stage-1 comparison with evidence for geometric inputs in the final policy and spatial understanding.

\paragraph{Geometry pathways at inference.}
We next examine the role of geometry during manipulation by
independently disabling the VLM-side and action-side geometric
pathways at the 4k and 20k checkpoints, without retraining
(Table~\ref{tab:geometry_intervention}).
The VLM-side intervention disables geometric fusion and geometry
DeepStack; the action-side intervention removes the geometric
residual while preserving the appearance pathway.
At both checkpoints, retaining either pathway yields higher
Google Robot VM/VA success regardless of whether the other
pathway is enabled, with both pathways together performing best.
With VLM-side geometry retained, disabling action-side geometry
reduces VM/VA by 5.2/4.5 percentage points at 4k and 5.9/3.0 points
at 20k. At 20k, drawer-opening success under VM falls from
36.1\% to 15.7\%.
These inference-time interventions show that the trained policies
rely on both geometric pathways; the effect of training without
geometry is measured in Table~\ref{tab:app_geometry_policy}.

\begin{table}[ht]
\centering
\small
\setlength{\tabcolsep}{6pt}
\caption{\textbf{Geometry pathways (\%).}
Google Robot VM/VA, re-evaluated at each checkpoint without
retraining.}
\label{tab:geometry_intervention}
\begin{tabular}{@{}cccccc@{}}
\toprule
\multicolumn{2}{c}{\textbf{Geometry}}
& \multicolumn{2}{c}{\textbf{4k}}
& \multicolumn{2}{c}{\textbf{20k}} \\
\cmidrule(lr){1-2}\cmidrule(lr){3-4}\cmidrule(l){5-6}
VLM-side & Action-side & VM & VA & VM & VA \\
\midrule
$\times$ & $\times$ & 56.3 & 56.4 & 75.7 & 71.5 \\
$\times$ & $\checkmark$ & 61.3 & 60.0 & 78.6 & 74.0 \\
$\checkmark$ & $\times$ & 57.7 & 60.9 & 77.8 & 72.7 \\
$\checkmark$ & $\checkmark$
& \textbf{62.9} & \textbf{65.4}
& \textbf{83.7} & \textbf{75.7} \\
\bottomrule
\end{tabular}
\end{table}

\paragraph{Answer conditioning.}
We mask the action expert from answer tokens and all subsequent tokens during both training and inference, while retaining image--instruction context and QA supervision. Under the answer-conditioned evaluation protocol, both variants still generate an answer at the first frame.

\begin{table}[ht]
\centering
\small
\setlength{\tabcolsep}{4pt}
\caption{\textbf{Answer conditioning.} Scores are percentages. VM = Visual Matching; VA = Variant Aggregation.}
\label{tab:app_answer_conditioning}
\resizebox{\linewidth}{!}{%
\begin{tabular}{@{}lccccc@{}}
\toprule
Model & Google Robot VM & Google Robot VA & SimplerEnv-Spatial & MMSI & MindCube \\
\midrule
SpaVLA & 83.1 & 75.1 & 65.6 & 48.6 & 95.1 \\
Without answer-to-action conditioning & 76.6 & 73.7 & 58.4 & 48.5 & 94.9 \\
\bottomrule
\end{tabular}}
\end{table}

Removing the connection reduces Visual Matching, Variant Aggregation, and SimplerEnv-Spatial by 6.5, 1.4, and 7.2 points, respectively, while MMSI and MindCube change little. This matched retraining comparison isolates the contribution of the answer-to-action connection with QA supervision held fixed.
At 4k updates, answer access improves VM from 58.5\% to 62.0\%, VA from
57.8\% to 62.7\%, SimplerEnv-Spatial from 37.6\% to 42.5\%, and WidowX
from 26.0\% to 34.4\%, while MMSI remains similar (47.5\% versus 47.7\%).

\paragraph{Progressive training versus joint training from the outset.}
We train the full model jointly from the original Qwen3-VL-4B, with newly initialized geometry-fusion and action modules. This bypasses Stages 1 and 2 and uses the final-stage data, batch size, objectives, and inference protocol.

\begin{table}[ht]
\centering
\small
\setlength{\tabcolsep}{3pt}
\caption{\textbf{Progressive training versus joint training from the outset.} Scores are percentages. VM = Visual Matching; VA = Variant Aggregation. Update counts refer to the joint-training stage.}
\label{tab:app_final_ablation}
\resizebox{\linewidth}{!}{%
\begin{tabular}{@{}lcccccc@{}}
\toprule
Training strategy & Joint-training updates & Google Robot VM & Google Robot VA & SimplerEnv-Spatial & MMSI & MindCube \\
\midrule
Progressive SpaVLA & 20k & 83.1 & 75.1 & 65.6 & 48.6 & 95.1 \\
Direct joint training & 20k & 61.7 & 46.2 & 33.2 & 47.7 & 93.7 \\
Direct joint training & 30k & 69.3 & 53.2 & 33.7 & 47.7 & 94.1 \\
Direct joint training & 40k & 72.7 & 57.6 & 35.8 & 46.6 & 93.1 \\
Direct joint training & 50k & 71.1 & 56.2 & 37.5 & 47.0 & 94.0 \\
Direct joint training & 60k & 66.1 & 48.8 & 35.4 & 46.1 & 94.3 \\
\bottomrule
\end{tabular}}
\end{table}

Extending direct joint training does not close the manipulation gap. At 20k updates, direct training achieves 61.7\% on Visual Matching, 46.2\% on Variant Aggregation, and 33.2\% on SimplerEnv-Spatial, compared with SpaVLA's 83.1\%, 75.1\%, and 65.6\%, respectively. From 40k to 50k updates, Visual Matching decreases from 72.7\% to 71.1\% and Variant Aggregation from 57.6\% to 56.2\%, while SimplerEnv-Spatial improves only modestly, from 35.8\% to 37.5\%. At 60k updates, Visual Matching and Variant Aggregation decrease further to 66.1\% and 48.8\%, and SimplerEnv-Spatial is 35.4\%. All three remain substantially below the progressive model. SpaVLA also retains higher MMSI and MindCube scores in these comparisons. These results support the progressive recipe for connecting spatial understanding to reliable manipulation.

\subsection{Ablations and Failure Analysis}
\label{app:geometry_full}
\label{app:answer_interface}
\label{app:intervention_breakdown}
\label{app:failure_analysis}

Table~\ref{tab:app_geometry_full} extends the geometry ablation in
Table~\ref{tab:ablations}(a) to all benchmarks, using the final Stage~1
models before action adaptation. Geometry improves nine of the eleven
spatial benchmarks and the spatial average, while SPAR-Bench decreases
by 3.3 percentage points.

\begin{table}[ht]
\centering
\caption{\textbf{Geometry ablation across all benchmarks} (\%).
Sp.\ Avg.\ averages the 11 spatial benchmarks, with SPBench averaged
across SI and MV; Gen.\ Avg.\ averages MMBench and MMMU.}
\label{tab:app_geometry_full}
\begingroup
\fontsize{8}{9.2}\selectfont
\setlength{\tabcolsep}{2pt}
\begin{tabular*}{\linewidth}{@{\extracolsep{\fill}}cccccccccccccc@{}}
\toprule
Geometry & MMSI & SAT & BLINK & CV & MindCube & Emb & View & SPAR & 3DSR & SPB & VSTI & Sp.~Avg. & Gen.~Avg. \\
\midrule
$\times$ & 37.8 & 69.3 & 58.4 & \textbf{85.7} & 84.2 & 77.0 & 50.2 & \textbf{77.7} & 48.3 & 60.1 & 50.6 & 63.6 & 64.5 \\
$\checkmark$ & \textbf{43.8} & \textbf{70.0} & \textbf{60.6} & 85.4 & \textbf{93.2} & \textbf{77.3} & \textbf{54.4} & 74.4 & \textbf{51.4} & \textbf{62.1} & \textbf{54.3} & \textbf{66.1} & \textbf{66.0} \\
\bottomrule
\end{tabular*}
\endgroup
\end{table}

We next examine how spatial answers affect control.
The inference strategies in Table~\ref{tab:answer_interface} share the
final 20k checkpoint and 1,440 evaluation episodes, with identical
generated answers for both answer-based strategies.
Retaining the instruction alongside the answer improves success over
answer substitution by 3.9 percentage points
(two-sided exact McNemar $p=0.001$).
These are inference settings of one policy; the training comparison is
reported in Table~\ref{tab:ablations}(d).
The substitution implementation samples and discards an initial action
chunk, changing subsequent action noise, so the comparison does not
isolate context retention under identical noise.

The answer interventions in Table~\ref{tab:app_intervention} further
examine target selection using the 4k checkpoint on 504 episodes
(72 per task), expanding Figure~\ref{fig:answer_intervention}.
Initial scenes and instructions are shared; only the first-frame answer
changes. Correct and counterfactual answers name the true target and
the alternative candidate in the model's answer format.
Manipulation requires a peak lift above 2\,cm for picking or planar
displacement above 3\,cm for moving.

\begin{table}[ht]
\centering
\caption{\textbf{Answer interventions by task.} All entries are percentages.
Task success refers to the true target. The final column measures
manipulation of the alternative object under a counterfactual answer.}
\label{tab:app_intervention}
\begingroup
\small
\setlength{\tabcolsep}{5pt}
\begin{tabular*}{\linewidth}{@{\extracolsep{\fill}}lcccc@{}}
\toprule
 & \multicolumn{3}{c}{Task success (\%)} & \shortstack{Alternative object} \\
\cmidrule(lr){2-4}
Task & Own & Correct & Counterfactual & manipulated (\%) \\
\midrule
Move, direction + metric & 51.4 & 80.6 & 0.0 & 95.8 \\
Move, ordinal (cans) & 86.1 & 90.3 & 0.0 & 94.4 \\
Move, ordinal (vegetables) & 31.9 & 31.9 & 0.0 & 55.6 \\
Pick, direction + metric & 51.4 & 48.6 & 1.4 & 52.8 \\
Pick, ordinal & 55.6 & 55.6 & 0.0 & 62.5 \\
Pick, relative (cubes) & 23.6 & 26.4 & 0.0 & 23.6 \\
Pick, camera rotation & 50.0 & 51.4 & 0.0 & 48.6 \\
\midrule
Overall & 50.0 & 55.0 & 0.2 & 61.9 \\
\bottomrule
\end{tabular*}
\endgroup
\end{table}

Gains from correct answers concentrate on initially wrong or ambiguous
answers; replacing already correct answers yields no aggregate improvement.
Counterfactual answers reduce true-target success to 0.2\% and increase
manipulation of the alternative object from 13.1\% to 61.9\%,
supporting the answer's role in target selection. Correct-answer
interventions are diagnostic and are excluded from the end-to-end results.

\begin{figure}[ht]
\centering
\includegraphics[width=0.8\linewidth]{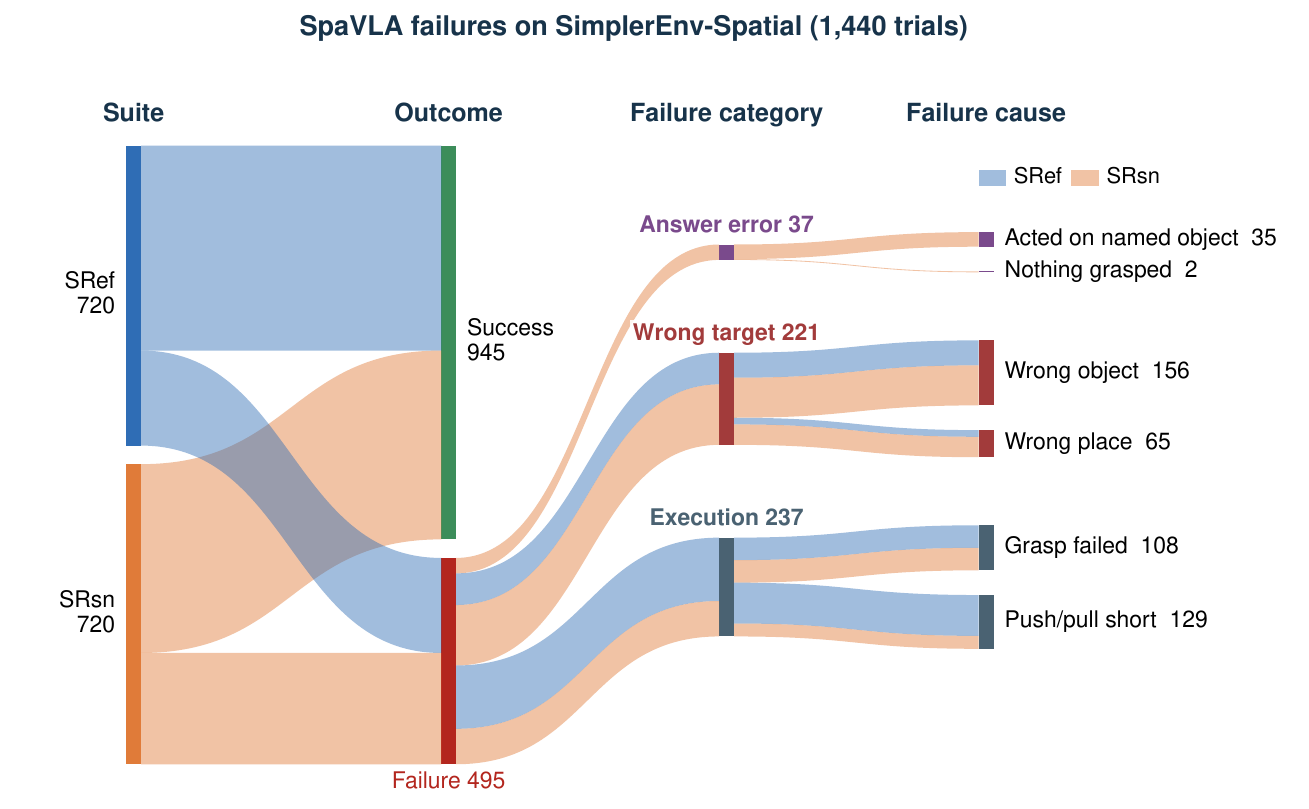}
\caption{\textbf{SpaVLA failures on SimplerEnv-Spatial.}
Band widths show episode counts by suite, outcome, failure category,
and failure cause. Answer error: the answer names a non-target object;
wrong target: wrong-target interaction, excluding answer errors;
execution: execution failure without the preceding target errors.}
\label{fig:app_failure_sankey}
\end{figure}

We analyze all 495 failures among the final checkpoint's 1,440
SimplerEnv-Spatial episodes. Simulator states, generated answers, and
task-completion conditions define three mutually exclusive categories
(Table~\ref{tab:app_failure}; Figure~\ref{fig:app_failure_sankey}).

\begin{table}[ht]
\centering
\small
\setlength{\tabcolsep}{6pt}
\caption{\textbf{Failure categories on SimplerEnv-Spatial.}}
\label{tab:app_failure}
\begin{tabular}{@{}lrr@{}}
\toprule
Failure category & Episodes & Share of failures \\
\midrule
Answer names a non-target object & 37 & 7.5\% \\
Wrong-target interaction, excluding the cases above & 221 & 44.6\% \\
Execution failure without the preceding target errors & 237 & 47.9\% \\
\midrule
Total & 495 & 100.0\% \\
\bottomrule
\end{tabular}
\end{table}

Answer/target-selection failures and execution failures account for
17.9 and 16.5 percentage points of the overall 34.4\% failure rate,
respectively. Thus, the analysis distinguishes resolving and grounding
the intended target from completing the physical interaction.

\begin{figure}[ht]
\centering
\includegraphics[width=\linewidth]{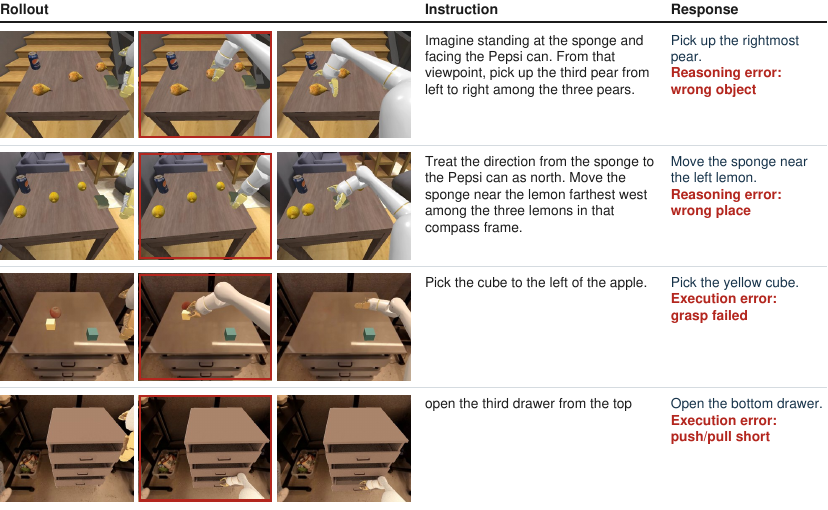}
\caption{\textbf{Representative failures.}
Wrong object and wrong destination are reasoning errors;
failed grasp and insufficient drawer motion are execution errors.
Each trajectory shows the initial, intermediate, and final frames.}
\label{fig:app_failure_examples}
\end{figure}

In the 648 episodes with name-identifiable candidates, generated answers
identify the correct target in 94.0\% of episodes. Success is 72.6\%
with a correct answer versus 5.1\% with an incorrect answer. In 35 of
the 37 failed episodes with an incorrect answer, the robot interacts with
the object named by that answer. This connects answer correctness to
observed target selection.
Figure~\ref{fig:app_failure_examples} shows representative trajectories.

\subsection{System~1 Execution}
\label{app:agent_loop_results}

Table~\ref{tab:app_agent_scripted} compares a fixed three-instruction
sequence with the GPT-6 planner on the same 104 configurations and
terminal success criteria.
The scripted sequence uses simulator-derived target references and
allows no retries; GPT-6 can issue up to eight instructions, including
corrections (Appendix~\ref{app:agent_loop_protocol}).
SpaVLA achieves the highest success in both settings.
This comparison combines instruction selection and corrective execution.

\begin{table}[ht]
\centering
\caption{\textbf{Scripted instructions versus GPT-6 planning.}
Success (\%) is averaged equally over the four suites.}
\label{tab:app_agent_scripted}
\begingroup
\small
\setlength{\tabcolsep}{15pt}
\begin{tabular}{lcc}
\toprule
Executor & Scripted instructions & GPT-6 planner \\
\midrule
$\pi_{0.5}$ & 14.1 & 21.4 \\
InstructVLA & 13.8 & 26.8 \\
InternVLA-M1 & 24.0 & 37.0 \\
SpaVLA & \textbf{51.8} & \textbf{69.0} \\
\bottomrule
\end{tabular}
\endgroup
\end{table}

\begin{samepage}
To complement task success, Table~\ref{tab:app_agent_planning_time}
decomposes the episode durations
reported in Table~\ref{tab:agent_loop}.
Planner time sums non-cached GPT-6 calls, including call overhead and
internal retries; cached replies are excluded from this component.
The remainder includes VLA serving, simulation, resets, and interaction
overhead (Appendix~\ref{app:agent_loop_protocol}); it does not isolate
VLA inference latency.
\par
\end{samepage}

\begin{table}[ht]
\centering
\caption{\textbf{Episode runtime components.} Mean seconds over all
104 attempts per executor, including failures.}
\label{tab:app_agent_planning_time}
\begingroup
\small
\setlength{\tabcolsep}{18pt}
\begin{tabular}{lcc}
\toprule
Executor & \shortstack{Non-cached\\planner time (s)}
& \shortstack{Remaining\\wall time (s)} \\
\midrule
$\pi_{0.5}$ & 80.2 & 74.0 \\
InstructVLA & 86.2 & 99.2 \\
InternVLA-M1 & 72.7 & 49.0 \\
SpaVLA & 57.1 & 63.0 \\
\bottomrule
\end{tabular}
\endgroup
\end{table}

\section{Data Construction and Statistics}
\label{sec:supp data pipeline}

The offline pipeline in Section~\ref{sec:data_construction} converts
RGB videos, synchronized robot states, instructions, and object lists
into temporal metric scene graphs, using available depth and calibration.
The graphs retain object identities, spatial relations, visibility,
and interaction evidence for QA generation; they are not policy inputs.
Following Figure~\ref{fig:data_pipeline}, Appendix~\ref{app:data_metric_geometry} covers perception, metric 3D reconstruction, and temporal scene graph construction, Appendix~\ref{app:data_qa_generation} covers Spatial QA generation, and Appendix~\ref{app:data_quality} evaluates annotation quality.

\subsection{Geometry and Temporal Scene Graphs}
\label{app:data_metric_geometry}
\label{app:data_temporal_graphs}

An episode with $T$ sampled frames, indexed by $t\in\{0,\ldots,T-1\}$, is
represented as a temporal scene graph
\begin{equation}
\mathcal G=\left(\mathcal V,\{\mathcal E_t\}_{t=0}^{T-1},
\mathcal O,\mathcal D,\mathcal P\right),
\label{eq:data_scene_graph}
\end{equation}
where $\mathcal V$ contains the retained object instances, $\mathcal E_t$
their metric relations at frame $t$, $\mathcal O$ occlusion evidence,
$\mathcal D$ deformation events, and $\mathcal P$ provenance, calibration
status, and quality information. Identity, visibility, motion, and geometric
reliability are stored separately, so an object that is temporarily unobserved
keeps its state and is not mistaken for a moving one. The pipeline first
recovers metric geometry in the robot-base frame, then estimates object states
over time, and finally computes metric relations.

\paragraph{Coordinate frame.}
Given intrinsics $K$ and the camera-to-base transform
$[R_{BC},\mathbf t_{BC}]$, a pixel $\mathbf u=(u,v,1)^\top$ at optical-axis
depth $z$ maps to the base-frame point
\begin{equation}
\mathbf p_B=R_{BC}(zK^{-1}\mathbf u)+\mathbf t_{BC}.
\label{eq:data_backprojection}
\end{equation}
Coordinates are in meters, with $+X$, $+Y$, and $+Z$ pointing forward, left,
and up in the robot-base frame, independent of image-relative directions.
Bridge and Fractal use predicted single-view depth and DROID uses stereo
depth, so the two follow separate calibration and depth pipelines.

\paragraph{Calibration and metric depth (Bridge, Fractal).}
We estimate each fixed camera's pose from image anchors on rigid gripper parts
and the synchronized end-effector poses. Several perspective-n-point
initializations are refined by minimizing a robust reprojection error that
accounts for the offset between each anchor and the recorded end-effector
origin; intrinsics and frame-timing offsets are refined where enabled. Bridge
uses an approximate intrinsic profile, and Fractal searches several
focal-length initializations before refining the remaining intrinsics.
Depth Anything~3~\citep{lin2026depthanything3} predicts metric depth for a
canonical focal length of 300\,px, so we first rescale its raw output
$D^{\mathrm{raw}}_t$ to the camera,
\begin{equation}
\widehat D_t=\frac{f_x}{300}\,D^{\mathrm{raw}}_t,
\label{eq:data_focal_scale}
\end{equation}
where $f_x$ is the camera's focal length in pixels at the model's processing
resolution (504\,px on the long side). Robot evidence then corrects this
depth as
\begin{equation}
D_t=a\widehat D_t+b,
\label{eq:data_depth_correction}
\end{equation}
with scale $a$ and additive bias $b$. The correction is fitted to three kinds
of robot-grounded evidence: the depths of the gripper anchors, robot-motion
baselines of sufficient length, and the gripper's dimensions from its CAD
model. Pose- and CAD-based estimates are combined when they agree, and a
separately validated pose--trajectory estimate is used when the gripper is
too poorly visible for the CAD estimate. We prefer a pure scale correction
($b=0$) and allow a bias only when the depth range is wide enough and the bias
improves accuracy on held-out frame blocks, each excluded from the estimates
it validates. Episodes without sufficient robot evidence keep the
focal-rescaled depth, and each episode records whether its depth was
corrected, verified, or kept at the focal-rescaled scale.

\paragraph{Stereo depth (DROID).}
For DROID, we use the stereo depth recovered offline from the original SVO
recordings, together with camera-specific intrinsics and the provided
camera-to-base calibration. After confirming that episodes, cameras, and
source frames correspond, we project the recorded end-effector point into each
fixed view and compare its depth along the camera axis with the observed depth
at that pixel. A fixed camera is used only if it provides at least three test
frames in which the point falls inside the image, and more than one third of
these frames have valid depth within 5\,cm of the projected value.

\paragraph{Object geometry and cross-view fusion.}
SAM~3.1~\citep{carion2026sam3} provides instance masks, prompted with the
object names in the instruction and object list; for DROID we also use the
RoboInter~\citep{li2026robointer} contact, box, and human-reviewed mask
annotations after aligning their identities and timestamps. Filtered depth
within each mask yields the object's center and bounding geometry in the base
frame. Predicted depth is filtered by percentile trimming, connectivity, and
statistical outlier removal; DROID depth is filtered by robust depth and
radial criteria and summarized by quantile-based oriented bounding boxes. In
DROID, instances are matched one-to-one across the two fixed views and fused
only when their centers agree and their RGB-D reprojections agree in both
directions; conflicting views are kept separate rather than averaged. Support
surfaces such as tables and countertops, whose visible portions differ between
views, are matched with plane and overlap checks. The wrist camera, localized
along the end-effector trajectory through a hand--eye transform, fills in
positions missing from the fixed views once co-visible frames confirm the
object's identity and geometry; each camera keeps its own masks.

\paragraph{Motion and interaction.}
A sparse-motion prior separates the static scene from the robot and the few
manipulated objects. Manipulated objects are identified from their
compatibility with the instruction and object list, end-effector proximity,
gripper opening and closing, mask changes, and motion evidence. When
CoTracker3~\citep{karaev2025cotracker3} point tracks are available, an affine
model fitted to background tracks removes camera motion, and points on the
robot are excluded from object-motion estimates. Activity intervals use
separate entry and exit thresholds, and action-specific rules handle
interactions such as pressing a button, which barely move the object's center.

\paragraph{Static objects and visibility.}
For each static object $i$, we cluster its relatively unoccluded masks around
a medoid mask and compute the temporal support of each pixel $\mathbf u$ in a
fixed view,
\begin{equation}
P_i(\mathbf u)=\frac{1}{|\mathcal C_i|}
\sum_{t\in\mathcal C_i}\mathbf 1[\mathbf u\in M_{i,t}],
\label{eq:data_static_consensus}
\end{equation}
where $M_{i,t}$ is the observed mask at frame $t$ and $\mathcal C_i$ is the
set of consistent frames. The majority-supported core, extended by connected
regions of lower support, forms the canonical mask $\overline M_i$, and robust
aggregation over reliable frames gives the object's center, extent, and
orientation. These estimates persist through occlusion rather than being
recomputed from partial masks. The currently visible part,
\begin{equation}
M^{\mathrm{vis}}_{i,t}=\overline M_i\setminus
\operatorname{dilate}(M_t^{\mathrm{robot}}),
\label{eq:data_visible_mask}
\end{equation}
where $M_t^{\mathrm{robot}}$ is the robot mask, is checked against the direct
observation. Partial and full occlusion, leaving the view, and tracking loss
are recorded as distinct states.

\begin{figure}[p]
\centering
\includegraphics[height=0.88\textheight]{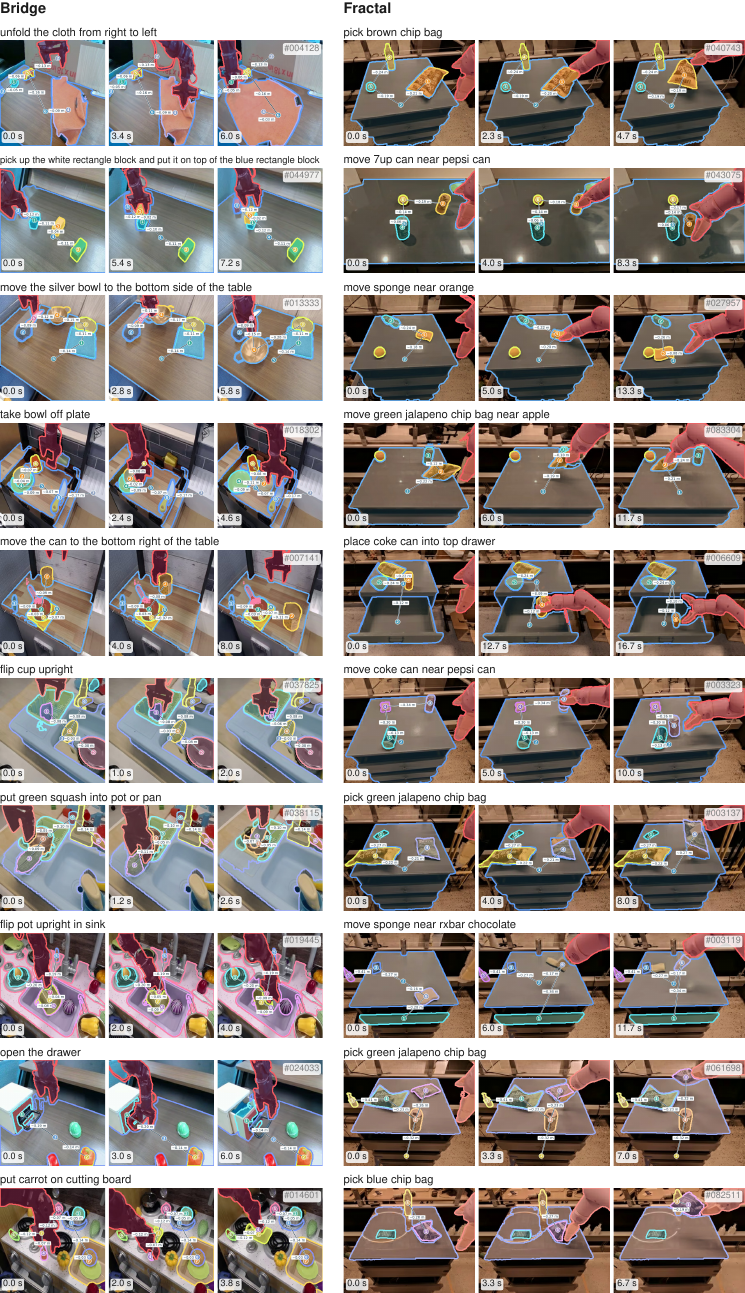}
\caption{Temporal scene graphs for 10 Bridge and 10 Fractal demonstrations,
three frames each. Object colors and IDs are episode-specific; edges show
approximate first-frame center distances. Masks include curated keyframes.}
\label{fig:scene_graph_examples}
\end{figure}

\paragraph{Manipulated and deformable objects.}
Manipulated objects keep per-frame geometry. Missing observations are filled
only by validated short-gap interpolation, trajectory models, or a carry model
that moves the object with the end-effector during detected contact and grasp
intervals; filled-in positions are kept distinct from measured ones. For
potentially deformable objects, we combine material and action priors with
interaction evidence and with temporal changes in point tracks, mask shape,
and bounding extent, excluding frames with heavy robot occlusion. Within the
interaction interval, masks are aligned by 2D translation and rotation, and
contact-local support, with contour differences as a fallback, locates the
deforming region; regions with enough pixel and depth support receive
base-frame geometry. Each event is labeled as a localized deformation, a
whole-object deformation, or insufficient evidence.
Figure~\ref{fig:scene_graph_examples} shows example graphs.

\paragraph{Metric spatial relations.}
For instances $i$ and $j$ with base-frame centers $\mathbf c_{i,t}$ and
$\mathbf c_{j,t}$, we use the displacement and distance
\begin{equation}
\mathbf r_{ij,t}=\mathbf c_{i,t}-\mathbf c_{j,t},\qquad
d_{ij,t}=\|\mathbf r_{ij,t}\|_2.
\label{eq:data_metric_relations}
\end{equation}
A directional label along axis $k\in\{X,Y,Z\}$ is assigned only when the
signed displacement along $k$ exceeds
\begin{equation}
\tau_{ij,k}=\max\!\left(0.03\,\mathrm m,
2\sqrt{\sigma_{i,k}^{2}+\sigma_{j,k}^{2}}\right),
\label{eq:data_direction_deadband}
\end{equation}
where $\sigma_{i,k}$ is the geometric spread of instance $i$ along $k$, or a
proxy for it when the instance moves. Static relations are stored once, and
relations involving moving instances keep time-indexed samples. Every
manipulation target and instruction-required reference has a supported metric
relation.

\subsection{Spatial Annotation and Dataset Statistics}
\label{app:data_qa_generation}
\label{app:data_statistics}

One GPT-5.6 request per demonstration produces Spatial Manipulation QA and Spatial Scene QA
from initial, middle, and final RGB frames alongside SAM instance maps
(three views per row for DROID), the source instruction, object inventory,
and qualified metric candidates with uncertainty intervals and direction
priors. Target references use the initial frame; destination references
use the final frame. Unknown geometry remains unknown, and measured,
consensus-derived, and predicted states are distinguished.
A rule-based planner assigns relative, metric, and reasoning slots with
reserves, targeting approximately six QA per family when evidence permits.
Metric candidates pass segmentation, visibility, robot-occlusion, and
geometry-confidence checks; distance-based disambiguation requires
non-overlapping intervals $\pm\max(0.15d,u_{95,i}+u_{95,j})$.

The following condensed template summarizes the annotation prompt;
images, instructions, object inventories, and candidate slots are
instantiated separately for each episode. Prompts were developed on
author-reviewed demonstrations.

\spavlapromptbox{Spatial QA annotation}{%
Generate English manipulation and scene QA for the supplied episode,
using its initial, middle, and final RGB views, instruction, object
inventory, and candidate slots. Use RGB to verify whole-object identities,
action roles, counts, and direction priors; use the middle view only to
track identity and motion. Derive centimeter distances only from supplied
3D measurements, preserving their endpoints and frames. For manipulation,
write an executable command that preserves all visually verified action
steps, sources, destinations, and support or containment conditions while
adding one spatial reference. A discrete reference must resolve exactly
one visible, action-compatible candidate from at least two; a destination
region must identify one verified final location. Answer by resolving
that reference. For scene QA, specify the queried frame without revealing
the answer. Count complete RGB-visible sets, including objects missed by
segmentation. Use camera-relative directions for Bridge/Fractal and
robot-relative directions for DROID, applying any stated viewpoint change.
Preserve supplied option order and answer keys. Return every requested
slot once as JSON, with a concise command, fact, or option letter; reject
unsupported or ambiguous slots. Do not invent objects, measurements,
actions, or slots.}

We check reply structure, episode and camera identities, frame mappings,
required objects, relation endpoints, and temporal consistency.
Required targets or references cannot be removed to obtain acceptance.
Graph acceptance, depth-scale verification, and semantic correctness
are checked separately.
Accepted QA fill the planned slots without rewriting their text.
Action-planning QA verify gripper-to-target direction and
distance in the robot-base frame, with the target matched to the
demonstrated object.

\begin{figure}[t]
\centering
\includegraphics[width=\linewidth]{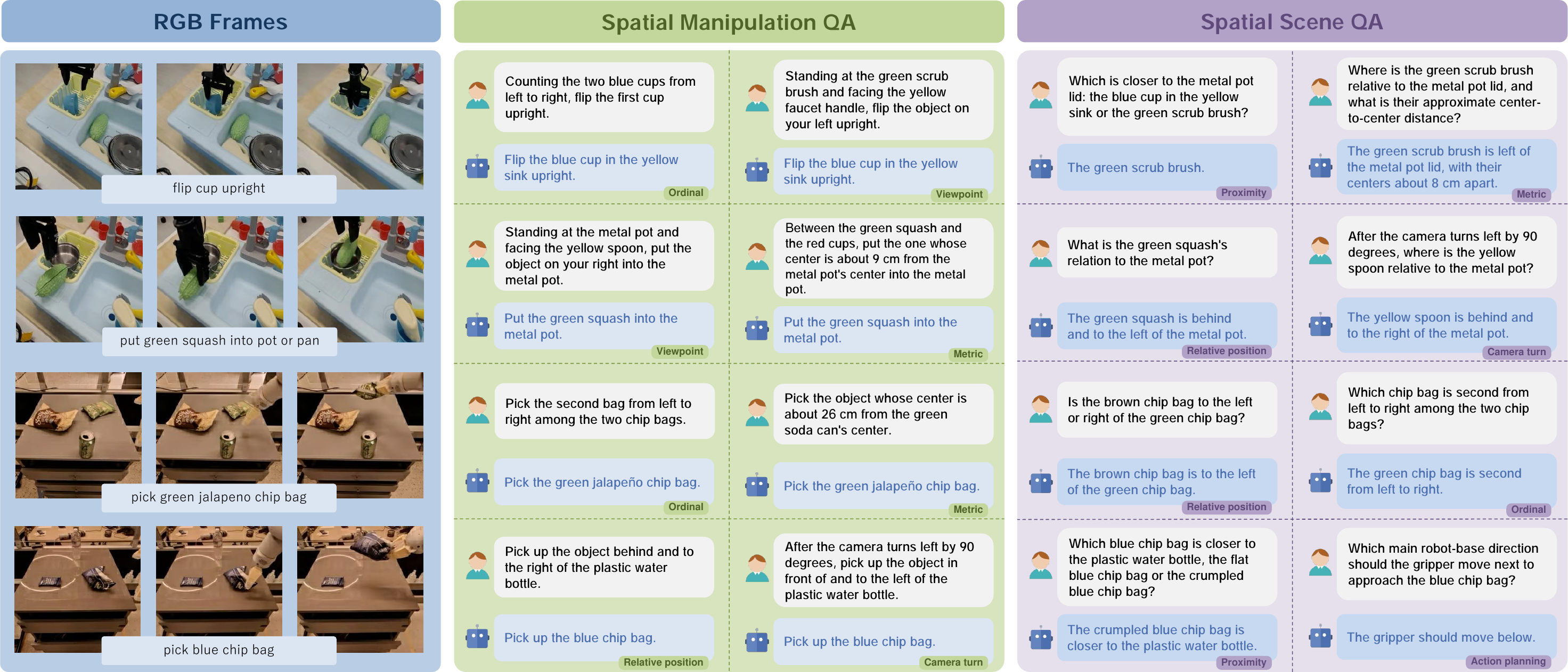}
\caption{Additional ManiSpatial examples from two Bridge and two Fractal
demonstrations, each with two Spatial Manipulation QA and two Spatial Scene QA. Tags identify
the spatial skill.}
\label{fig:dataset_examples}
\end{figure}

Spatial Manipulation QA are aligned to complete action windows without changing
recorded actions; episodes lacking an accepted pair use the original
instruction. Spatial Scene QA supervise the frame they annotate.
Offline annotation can inspect initial and final states, while the
policy receives only its current observation.
Figure~\ref{fig:dataset_examples} illustrates the QA.

\begin{figure}[ht]
\centering
\includegraphics[width=\linewidth]{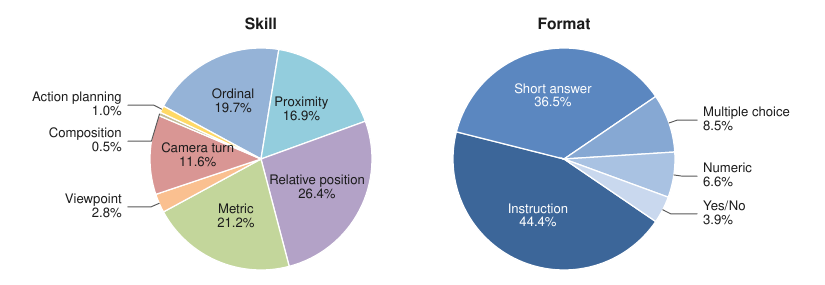}
\caption{ManiSpatial distributions by skill and answer format.
Instruction denotes the resolved answer of a Spatial Manipulation QA.}
\label{fig:qa_stats}
\end{figure}

ManiSpatial-565K contains 565{,}305 QA pairs from 54{,}000 demonstrations:
251{,}057 Spatial Manipulation QA and 314{,}248 Spatial Scene QA
(Table~\ref{tab:data_sources}). Figure~\ref{fig:qa_stats} shows the
skill and answer-format distributions. Manipulation answers are resolved
instructions; scene answers are short text, option letters, or numbers.
SimplerEnv-Spatial evaluates six of these skills and additionally tests
an object-defined compass frame absent from the dataset.

\begin{table}[ht]
\centering
\small
\caption{ManiSpatial demonstrations and QA pairs by source.}
\label{tab:data_sources}
\begin{tabular}{lrrrr}
\toprule
Source & Demonstrations & Spatial Manipulation QA & Spatial Scene QA & Total \\
\midrule
Bridge~V2~\citep{bridgev2} & 21{,}025 & 93{,}326 & 118{,}363 & 211{,}689 \\
Fractal~\citep{rt1} & 29{,}047 & 148{,}674 & 174{,}871 & 323{,}545 \\
DROID~\citep{droid} & 3{,}928 & 9{,}057 & 21{,}014 & 30{,}071 \\
\midrule
Total & 54{,}000 & 251{,}057 & 314{,}248 & 565{,}305 \\
\bottomrule
\end{tabular}
\end{table}

\subsection{Annotation Quality}
\label{app:data_geometric_consistency}
\label{app:droid_kinematic_check}
\label{app:data_quality}

\paragraph{Annotation verification.}
Annotations use initial, middle, and final RGB observations, instance masks, the original demonstration instruction, and geometric candidates. Geometric provenance and scale-verification status are recorded separately from QA acceptance. Verification checks object identity, reference uniqueness, the demonstrated target, and the placement outcome. Metric candidates additionally pass visibility and geometric-confidence checks; distance-based disambiguation requires non-overlapping uncertainty intervals. Ambiguous or unsupported QA candidates are rejected, followed by structural and temporal consistency checks. In 2,500 sampled trajectories, 6,358 of 40,617 candidate slots were rejected (15.7\%).

\paragraph{Human audit.}
We conducted a human audit of 1,406 QA pairs from 150 randomly sampled trajectories. Two human reviewers independently reviewed answer semantics, reference uniqueness, and target preservation, with disagreements adjudicated by a third reviewer. Table~\ref{tab:app_human_audit} distinguishes QA containing explicit numerical distances in the question, answer, or options. Numerical values received plausibility checks; metric accuracy was measured separately.

\begin{table}[ht]
\centering
\small
\setlength{\tabcolsep}{6pt}
\caption{\textbf{Human audit of ManiSpatial QA.} Percentages are computed within each row under the stated audit criteria.}
\label{tab:app_human_audit}
\begin{tabular}{@{}lrcc@{}}
\toprule
QA category & QA pairs & Accepted (\%) & Ambiguous (\%) \\
\midrule
Without explicit distance values & 1,060 & 93.7 & 1.0 \\
With explicit distance values & 346 & 93.1 & 0.6 \\
\midrule
Total & 1,406 & 93.5 & 0.9 \\
\bottomrule
\end{tabular}
\end{table}

A complementary GPT-6 Astra review of 74,444 QA pairs from 7,500 trajectories accepts 92.7\%, without access to human judgments.

\paragraph{Metric validation.}
For metric validation, we apply our annotation pipeline, including the focal-length rescaling of Equation~\ref{eq:data_focal_scale}, to DROID RGB observations and compare its estimated object-to-object distances with reference distances computed from DROID's sensor depth. Across 12,312 object pairs from 3,224 trajectories, the median absolute distance error is 4.1\,cm, with a relative error of 14.2\%; 82.0\% of the evaluated pairs are within 10\,cm of the reference. Directional relations agree with sensor-depth-derived references in 97.3\% of 24,970 judgments.

\paragraph{Cross-view evaluation.}
We independently rerun annotation on both fixed views of 1,000 Bridge
episodes sampled proportionally across 54 chunks from 8,994 eligible
episodes. The runs share object lists and robot records, accepting
777 primary views, 631 auxiliary views, and 556 episodes in both.

We compare static objects and initial manipulated-object positions,
reporting support surfaces separately because their visible centers
vary with viewpoint. For pairwise distances $d^{(0)}_{ij}$ and
$d^{(1)}_{ij}$, absolute and relative discrepancies are
\begin{equation}
\Delta_{ij}=|d^{(0)}_{ij}-d^{(1)}_{ij}|,\qquad
\delta_{ij}=\frac{\Delta_{ij}}
{\max((d^{(0)}_{ij}+d^{(1)}_{ij})/2,10^{-6}\,\mathrm m)}.
\label{eq:app_gc_discrepancy}
\end{equation}
Distance-order agreement compares the sign of $d_{ij}-d_{ik}$ across
views for a common anchor $i$, excluding exact ties. The separation
margin is $m=|d^{(0)}_{ij}-d^{(0)}_{ik}|/
\max(\min(d^{(0)}_{ij},d^{(0)}_{ik}),10^{-8}\,\mathrm m)$.
Confidence intervals resample episodes to account for within-trajectory
dependence.

\begin{figure}[ht]
\centering
\includegraphics[width=\linewidth]{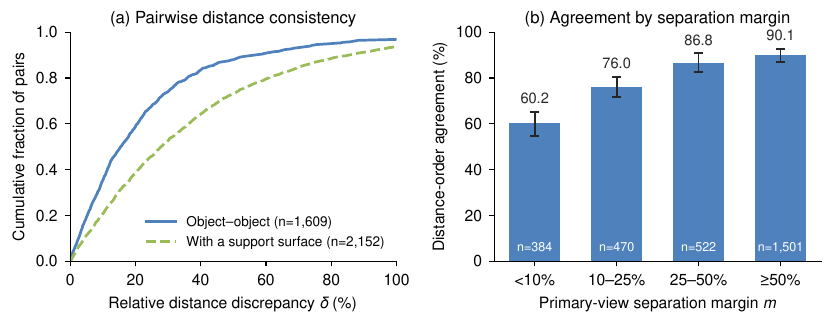}
\caption{Cross-view geometric consistency. Left: pairwise discrepancy
CDFs, retaining pairs beyond the displayed range in the denominator.
Right: distance-order agreement by separation margin, with 95\%
episode-bootstrap intervals.}
\label{fig:app_gc_consistency}
\end{figure}

Across 1,609 object pairs from 450 episodes, median discrepancies are
2.0\,cm [1.8, 2.2] and 15.5\% [13.8, 17.6]
(95\% intervals). The 2,152 pairs involving support surfaces have
larger relative discrepancy, 27.9\% [26.1, 30.1]. Distance-order
agreement over 2,877 comparisons from 303 episodes is
83.2\% [80.6, 85.7]. It rises from 60.2\% below a 10\%
separation margin to 76.0\%, 86.8\%, and 90.1\% in the
10--25\%, 25--50\%, and at-least-50\% groups,
respectively (Figure~\ref{fig:app_gc_consistency}). This supports
uncertainty-based filtering of comparative annotations.

\paragraph{Kinematic consistency on DROID.}

We evaluate 1,380 of 3,960 released DROID graphs with one manipulated
rigid object, one gripper-closure segment, directly measured fixed-view
endpoints, and at least 10\,cm of kinematic displacement. Closure uses
a fraction above 0.3 at 5\,Hz, merging one-frame gaps. Object endpoints
are the earliest direct observation before closure and the latest more
than one frame after it. The reference uses the end-effector position
plus 0.15\,m along the tool's $z$ axis at the closure segment's endpoints.

For median reference displacement 21.0\,cm, median absolute and relative
displacement-length discrepancies are 2.3\,cm [2.2, 2.5] and
10.7\% [10.0, 11.5] (95\% episode-bootstrap intervals).

The audits and geometric checks directly quantify annotation reliability.

\section{Implementation and Training Details}
\label{sec:supp implementation}

\subsection{Model Configuration}
\label{app:spavla_model_details}

\method~uses Qwen3-VL-4B, VGGT-1B, and DINOv2-L-reg.
The language decoder has 36 layers of width 2,560; the semantic
vision encoder has 24 blocks of width 1,024, and VGGT supplies
2,048-dimensional features.
The semantic and geometry streams use patch sizes 16 and 14 on
the same even grid; for example, a square image uses $576\times576$
and $504\times504$ inputs, respectively. Other aspect ratios use
corresponding grids. Geometry inputs are bottom-padded within each
device batch, and only valid-grid features are retained.
VGGT jointly encodes views from the same example.

The fusion connector uses 16 attention heads of total width 2,048.
For semantic tokens $V$, camera-modulated geometry $\widetilde G$,
and camera latent $c$, its attention output is
\begin{equation}
\label{eq:supp_geometry_attention}
\begin{aligned}
Q&=\phi_q(\operatorname{LN}(V)), & C&=\phi_c(c),\\
K&=\phi_k(\widetilde G), & U&=\phi_v(\widetilde G),\\
Z&=\operatorname{LN}\!\left(\phi_o\!\left(
\operatorname{MHA}(Q,[C;K],[C;U])\right)\right),
\end{aligned}
\end{equation}
where each $\phi$ is a learned affine projection.
A SwiGLU branch maps $Z$ to the residual in
Equation~\ref{eq:geometry_fusion}; its output projection is
zero-initialized. The camera token enters fusion memory only.
Three additional projectors map VGGT layers 11, 17, and 23 to
language width, supplementing visual DeepStack blocks 5, 11,
and 17 after language blocks 0, 1, and 2, respectively
(zero-based indices).
Each projector applies layer normalization, concatenates a
$2\times2$ patch neighborhood, and uses a two-layer GELU MLP
with a zero-initialized output projection.
Injection is restricted to visual-token positions.

The action expert has 36 layers, hidden width 768, and feed-forward
width 2,304. Its scene resampler uses 64 learned queries and four
blocks. Each block attends to DINO appearance features, then to a
learned softmax-weighted combination of projected VGGT features
through gated attention, followed by a feed-forward update.
We predict $H=16$ actions with $d_a=7$ control dimensions padded to $D=32$.
No proprioception is supplied; a projected zero state provides a
constant token. Flow time conditions both noisy-action embeddings
and action blocks.

\subsection{Training and Inference}
\label{app:spavla_sampling}
\label{app:spavla_optimization}
\label{app:spavla_inference}

\paragraph{Training data.}
Stage~1 samples spatial QA from SenseNova-SI-800K,
the SPAR-7M training split, the MindCube training set,
and EmbSpatial-SFT, alongside general VQA from
LLaVA-OneVision.
Stage~2.1 adapts the action branch on Fractal
demonstrations, following earlier action training
on Bridge, DROID, and Fractal.
Stage~2.2 combines Bridge and Fractal trajectories
with spatial and general VQA from SPAR-7M, SenseNova-SI,
LLaVA-OneVision, VST, MindCube, EmbSpatial-SFT,
RefCOCO/RefCOCOg, and SAT-v2.
Stage~3 retains these VQA sources but uses Bridge, Fractal,
and DROID trajectories augmented with our Spatial Manipulation QA,
together with additional Spatial Scene QA supervision.
For datasets with corresponding evaluations, we use
only the designated training partitions, excluding
SPAR-Bench, MindCube-Tiny, EmbSpatial-Bench, and
the SAT real-image test set.

For Fractal, the annotation-bearing group contains 29,047 episodes and
the remaining group 58,165, yielding 2,405,168 complete 16-step action
windows. Within this source, windows from the annotated and remaining
groups receive sampling weights of three and one, respectively.
Within the annotated group, each exposure uses a Spatial
Manipulation QA pair with probability 0.8 and the original instruction
otherwise; unavailable pairs also fall back to the original
instruction.
Spatial Scene QA provides additional language
supervision. The full-VLM schedule uses a $3{:}1$ ratio of VQA to
robot exposures.
For the final joint-training segment, the configured sampling shares
within the VQA stream are listed in Table~\ref{tab:app_vqa_mix}.
The ManiSpatial row covers QA-only exposures; Spatial Manipulation QA
aligned with actions are sampled through the robot stream.

\begin{table}[ht]
\centering
\small
\setlength{\tabcolsep}{6pt}
\caption{\textbf{VQA sampling shares in the final joint-training segment} (\% of VQA exposures). Shares are rounded; batch-alignment padding accounts for less than 0.01\%.}
\label{tab:app_vqa_mix}
\begin{tabular}{@{}lr@{\hspace{18pt}}lr@{}}
\toprule
Source & Share & Source & Share \\
\midrule
SPAR & 39.8 & MindCube & 2.8 \\
SenseNova & 27.2 & RefCOCO & 1.4 \\
LLaVA (general VQA) & 16.7 & RefCOCOg & 1.4 \\
VST & 3.7 & SAT & 1.0 \\
EmbSpatial & 2.8 & ManiSpatial QA & 3.3 \\
\bottomrule
\end{tabular}
\end{table}

\paragraph{Training setting.}
Table~\ref{tab:training_schedule} gives the hyperparameters for the
stages in Section~\ref{sec:training}.
Language-attention LoRA targets query, key, value, and output
projections with rank 128, scaling 256, and dropout 0.05.
Joint training uses AdamW with $(\beta_1,\beta_2)=(0.9,0.95)$,
$\epsilon=10^{-8}$, gradient clipping at 1.0, and weight decay
0.01 for the action branch and zero for the VLM.
Stage~1 instead uses 3\% warmup, $\beta_2=0.999$, and weight
decay 0.01.
VGGT and DINO remain frozen; other trainable modules and answer
visibility follow the stage definitions in Section~\ref{sec:training}.

Stage~1 spatial pretraining spans 45k optimizer steps on 64 A100 GPUs.
Stage~2.1 action adaptation runs for 45k steps on 40 GPUs, and Stage~2.2 comprises 10k LoRA co-training steps on the same computation budget.
After merging the adapters, Stage~3 performs 20k steps of
joint fine-tuning on 96 GPUs.

\begin{table*}[t]
\centering
\small
\setlength{\tabcolsep}{5pt}
\caption{Training hyperparameters. Language learning rates apply
to LoRA adapters in Stage~2. Visual/fusion rates cover projectors and
fusion modules, plus the semantic vision encoder in Stage~3.
A dash denotes a frozen or absent parameter group.}
\label{tab:training_schedule}
\begin{tabular}{lrrrr}
\toprule
Stage & Language LR & Visual/fusion LR & Action LR
& $\lambda_{\mathrm{text}}$ \\
\midrule
1: Spatial pretraining & $2\!\times\!10^{-7}$
& $2\!\times\!10^{-6}$ & --- & 1 \\
2.1: Action adaptation & $1\!\times\!10^{-5}$
& --- & $5\!\times\!10^{-5}$ & 0 \\
2.2: LoRA co-training & $5\!\times\!10^{-5}$
& --- & $5\!\times\!10^{-5}$ & 0.05 \\
3: Joint fine-tuning & $1\!\times\!10^{-5}$
& $5\!\times\!10^{-6}$ & $5\!\times\!10^{-5}$ & 0.10 \\
\bottomrule
\end{tabular}
\end{table*}

For a normalized, padded action chunk $\bar A_t$, Gaussian noise
$\epsilon$, and valid-dimension mask $m_d$, the flow-velocity loss is
\begin{equation}
\label{eq:supp_action_loss_expanded}
\mathcal L_{\mathrm{act}}=
\mathbb E\!\left[
\frac{\displaystyle\sum_{h=1}^{H}\sum_{d=1}^{D}m_d
\left|v_\theta(X_{t,\tau},\tau)_{h,d}-(\epsilon-\bar A_t)_{h,d}\right|}
{H\displaystyle\sum_{d=1}^{D}m_d}
\right].
\end{equation}
We draw $s\sim\operatorname{Beta}(1.5,1.0)$ and set
$\tau=0.999s+0.001$.
Each action example uses one noise/time draw in action-only
training and four in co-training, sharing visual encodings.
We set $\lambda_{\mathrm{act}}=1$; text weights appear in
Table~\ref{tab:training_schedule}.
Text loss averages supervised assistant tokens, while action loss
averages examples with valid action targets.

\paragraph{Inference.}
Answer-conditioned control generates a spatial answer from the
current observation and instruction, then re-encodes the completed
context to cache layer-wise keys and values for action sampling.
Direct instruction control omits the answer.
Starting from Gaussian noise, we integrate with ten Euler steps
from $\tau=1$ to $0$ and convert predictions to robot commands
using the embodiment's action statistics.
Answer frequency and executed chunk length follow the evaluation
protocols in Appendix~\ref{app:evaluation}.

\paragraph{Inference latency.}
In answer-conditioned mode, answer generation occurs once per evaluated episode.
Subsequent predictions reuse the first-frame answer with updated observations, without further language decoding.
The direct instruction-to-action reference omits answer conditioning.
On one A100-80GB, with bf16, batch size 1, original image resolutions, and ten flow steps, image-to-action timing is reported in Table~\ref{tab:app_latency}.
Timing includes preprocessing and returning the $16\times7$ action chunk to the CPU, after compilation and warm-up.
The implementation uses compilation, CUDA graphs, fused projections, and image-feature reuse without changing the architecture, input resolutions, or flow-step count.
Steady-state answer-conditioned latency is comparable to direct instruction-to-action prediction.

\begin{table}[ht]
\centering
\small
\setlength{\tabcolsep}{3pt}
\caption{\textbf{Image-to-action latency.}}
\label{tab:app_latency}
\resizebox{\linewidth}{!}{%
\begin{tabular}{@{}llrr@{}}
\toprule
Prediction & Answer usage & Latency (ms) & p95 (ms) \\
\midrule
Initial answer-conditioned prediction & Generate an answer and condition actions on it & 211.0 & 280.0 \\
Subsequent answer-conditioned predictions & Reuse the first-frame answer; no further language decoding & 96.8 & 98.9 \\
Direct instruction-to-action prediction & No generated-answer condition & 96.2 & 98.7 \\
\bottomrule
\end{tabular}}
\end{table}

\section{Evaluation and Benchmark Details}
\label{app:evaluation}

\subsection{Benchmark Setup}
\label{app:eval_vqa}
\label{app:benchmark_overview}
\label{app:eval_simplerenv}
\label{app:eval_checkpoints}

Spatial understanding is evaluated on
CV-Bench~\citep{tong2024cambrian}, BLINK~\citep{fu2024blink},
MMSI-Bench~\citep{yang2025mmsibench}, MindCube-Tiny~\citep{wang2025mindcube},
ViewSpatial~\citep{li2025viewspatial}, EmbSpatial~\citep{du2024embspatial},
SAT~\citep{ray2024sat}, SPAR-Bench~\citep{zhang2025spar},
3DSRBench~\citep{ma20243dsrbench}, SPBench-SI/MV~\citep{li2025spatialladder},
and VSTI-Bench~\citep{fan2025vlm3r}; general understanding uses
MMMU~\citep{yue2023mmmu}, MMBench~\citep{liu2023mmbench}.
We use VLMEvalKit~\citep{vlmevalkit} and benchmark-specific code,
with greedy decoding, deterministic scoring, and native baseline
preprocessing and chat templates.
The output limit is 512 tokens (8,192 for Qwen3-VL-4B on MMMU).
On MMSI-Bench, SpaVLA uses the original questions; baselines use the
better of the original and option-letter-only prompts.
VSTI-Bench uses the corrected release with 32 frames.

We evaluate Google Robot under Visual Matching (VM) and Variant
Aggregation (VA), and WidowX on four Bridge tasks~\citep{simplerenv}.
Google Robot's score averages Pick Coke Can, Move Near, and Drawer
(the mean of Open and Close), recording success at the first
satisfying step~\citep{xvla}.
Our Google Robot evaluations average three seeds.
WidowX uses 2 random seeds per task, 120-step episodes, and final-step
success; the released InstructVLA generalist retains its native
evaluator. Its overall score averages the four tasks.
Standard Google Robot tasks use the original instruction without
spatial-answer generation.

The main understanding, Google Robot, and SimplerEnv-Spatial results
use the same final 20k Stage-3 checkpoint, also used for Full in
Table~\ref{tab:ablations}(b).
Table~\ref{tab:ablations}(a) evaluates Stage-1 models, (b) compares
training recipes, and (c) evaluates training schedules at 4k updates.
The geometry and answer-conditioning ablations share the full model's
parent checkpoint, data schedule, batch size, and 20k final-stage budget.

Adapted InstructVLA, InternVLA-M1, and $\pi_{0.5}$ ($^{\dagger}$)
are trained on our data.
Standard SimplerEnv scores for OpenVLA, SpatialVLA, and Magma are
published results~\citep{cogact,qu2025spatialvla,chen2025internvla,magma};
we evaluate their released checkpoints on SimplerEnv-Spatial.
For $\pi_{0.5}$ without $^{\dagger}$, we evaluate its Fractal/Bridge
checkpoint on Google Robot and SimplerEnv-Spatial and use the
reported WidowX score.

\subsection{SimplerEnv-Spatial}
\label{app:simplerenv_spatial}

The 20 Google Robot tasks comprise ten Spatial Referring (SRef)
tasks---ordinal, proximity, and directional references---and ten
Spatial Reasoning (SRsn) tasks involving metric distances,
imagined viewpoints, or object-defined compass frames
(Table~\ref{tab:simplerenv_spatial_tasks}).
Twelve tasks involve objects absent or rare in our spatial
annotations; the OOD designation is specific to these annotations.
Cubes are enlarged from 3\,cm to 5\,cm for the Google gripper.
Tasks use either VM real-image overlays or eight VA variants of
backgrounds, lighting, table textures, and distractors.

Instructions are generated from settled simulator states and
validated at reset: the spatial constraint must uniquely identify
the target, with multiple candidates remaining when it is removed.
Validation margins are 18\,px between image candidates, 2.5\,cm for
nearest/farthest comparisons, and a 3\,cm directional deadband.
The stated metric distance must be within 1\,cm of the target's
and differ by at least 4\,cm from every competitor's distance.
Front points away from the robot in its base frame; imagined camera
turns are in-place $90^\circ$ yaws.

Models share 72 trials per task (1,440 total) and a 120-step budget.
Success is recorded at the first satisfying step:
\emph{pick} requires grasping and lifting the designated target
by more than 1\,cm without other contact; grasping a distractor fails.
\emph{Move} requires the source to move more than 5\,cm, finish
within 10\,cm of the destination surface and at least 1\,cm closer
to it than to alternatives; other objects move less than 5\,cm.
\emph{Drawer} requires the target to open at least 15\,cm while
other drawers move at most 3\,cm.
Scores average tasks within each suite and weight both suites equally.
Released OpenVLA, SpatialVLA, and Magma retain native SimplerEnv
implementations; adapted baselines share SpaVLA's deployment settings.
SpaVLA retains one answer generated from the initial observation
throughout the instruction; InstructVLA uses native answer-before-action
inference.

\begin{table}[htbp]
\centering
\small
\setlength{\tabcolsep}{3pt}
\caption{SimplerEnv-Spatial tasks and SpaVLA success rates (\%; 72 trials
per task). $^*$ marks tasks involving objects absent or rare in our
spatial annotations.}
\label{tab:simplerenv_spatial_tasks}
\begin{tabular*}{\linewidth}{@{\extracolsep{\fill}}llcr@{}}
\toprule
Task & Instruction type & Setting & Success \\
\midrule
SRef-1 & Move can near apple by order & VM & 98.6 \\
SRef-2$^*$ & Move Pepsi near $n$-th lemon & VM & 95.8 \\
SRef-3 & Pick can by order & VM & 88.9 \\
SRef-4$^*$ & Pick closest/farthest pear to sponge & VA & 73.6 \\
SRef-5$^*$ & Pick $n$-th closest pear to sponge & VA & 63.9 \\
SRef-6$^*$ & Move sponge near $n$-th pear & VA & 68.1 \\
SRef-7$^*$ & Pick $n$-th lemon & VA & 69.4 \\
SRef-8$^*$ & Move carrot/eggplant near sponge by order & VM & 48.6 \\
SRef-9$^*$ & Pick cube left/right of apple & VM & 47.2 \\
SRef-10 & Open $n$-th drawer & VM & 29.2 \\
\midrule
SRsn-1 & Pick can after imagined camera turn & VM & 86.1 \\
SRsn-2 & Move can by direction and distance & VM & 75.0 \\
SRsn-3 & Pick can by direction and distance & VM & 72.2 \\
SRsn-4 & Move fruit by direction and distance & VM & 70.8 \\
SRsn-5$^*$ & Pick pear from imagined viewpoint & VA & 62.5 \\
SRsn-6$^*$ & Pick lemon from imagined viewpoint & VA & 54.2 \\
SRsn-7$^*$ & Pick pear at specified distance & VA & 54.2 \\
SRsn-8$^*$ & Move sponge near lemon in compass frame & VA & 55.6 \\
SRsn-9$^*$ & Pick pear by direction and distance & VA & 56.9 \\
SRsn-10 & Move sponge near apple in compass frame & VA & 41.7 \\
\bottomrule
\end{tabular*}
\end{table}

\subsection{System~1 Execution with GPT-6}
\label{app:agent_loop_protocol}

All systems use GPT-6 Astra with low reasoning effort on
104 shared configurations: spatial tidy (24), spatial drawer (16),
and named-object rearrangement with lying/upright cans (32 each,
covering VM and three visual variants).
Table~\ref{tab:agent_loop} weights the four suites equally.
All goals must hold at termination. For each of three cans $i$,
assigned landmark $j$ (apple/sponge), and alternative $k$, rearrangement
requires $d(i,j)<r_i+r_j+0.10$ and $d(i,j)+0.01<d(i,k)$;
$d$ is horizontal center distance and $r$ the horizontal bounding-box
half-diagonal, in meters.
Drawer success requires the designated left/right can to contact the
top-drawer bottom and end over 3\,cm below its initial settled height,
the distractor not to meet this criterion, and drawer joint position
at most 0.05.

As System~2, GPT-6 plans initially, at gripper-command events, or at
the 120-step instruction limit. Its RGB views are $640\times512$;
the first request receives only the current view. Episodes allow eight
instructions with arm resets between them. Executors retain native
inference without task-specific training. SpaVLA retains one generated
answer per instruction for control without returning it to GPT-6.
The boxes below condense the runtime prompts, with task-specific
inputs inserted at each request.

\spavlapromptbox{GPT-6 task planner}{%
You are the high-level planner of a robot whose visuomotor policy
executes one instruction at a time. Use the task, instruction history,
and available task-initial, instruction-initial, and current camera views
to assess progress. Follow the suite's permitted move, open, close,
and place forms, using camera-view ordinal or distance references
where required and object names otherwise. Check the current operation
and earlier placements. Return one JSON object selecting
\texttt{execute}, \texttt{continue}, \texttt{finish}, or \texttt{give\_up};
\texttt{execute} includes the next instruction, remaining plan, and a
short reason. Repeat or repair unsuccessful operations, and finish
only when the whole task is complete.}

Direct control uses $320\times256$ RGB and the used-step count,
with a 10,800\,s wall-time cap and no automatic arm resets.
Neither direct-control condition receives table height, object dimensions
or coordinates, depth, segmentation, waypoints, or success labels.

\spavlapromptbox{GPT-6 direct controller}{%
Control the robot from its current camera image, end-effector position,
gripper state, and interaction history. Output up to eight end-effector
actions per chunk, with translation in centimeters, rotation in degrees,
and a binary gripper command. Keep each step within 3\,cm and
$10^\circ$ per axis, observe again after each chunk, and continue until
completion or the 960-step budget is exhausted. Use the robot base
frame: $x$ forward, $y$ left, and $z$ up. For \textit{robot-info},
additionally use finger opening and closing direction, calibrate motion
through small observed moves, and apply the supplied grasping,
pushing, and drawer guidance.}

Wall time averages all attempts, including failures and online
inference, simulation, and interaction overhead. Simulation pauses
during inference. Different caching, concurrency, service conditions,
and observation, reset, and recording interfaces make these
implementation-level timings rather than controlled latency measurements.
Appendix~\ref{app:agent_loop_results} gives the runtime decomposition.

\begin{figure}[p]
\centering
\includegraphics[width=0.94\linewidth,height=0.9\textheight,keepaspectratio]{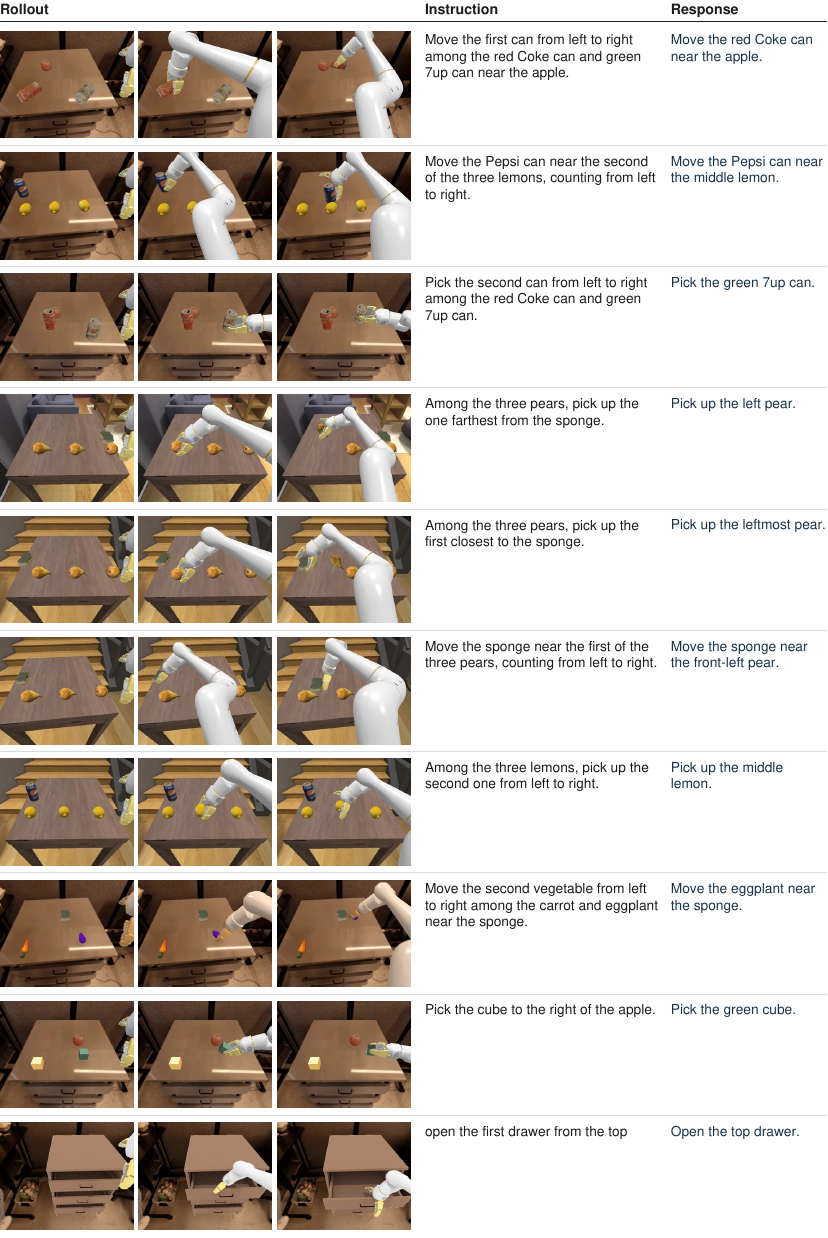}
\caption{\textbf{Spatial Referring rollouts.} Successful SpaVLA examples
with the instruction and generated answer. Frames show the initial
observation, first successful step, and final state.}
\label{fig:app_sref_examples}
\end{figure}

\begin{figure}[p]
\centering
\includegraphics[width=0.94\linewidth,height=0.9\textheight,keepaspectratio]{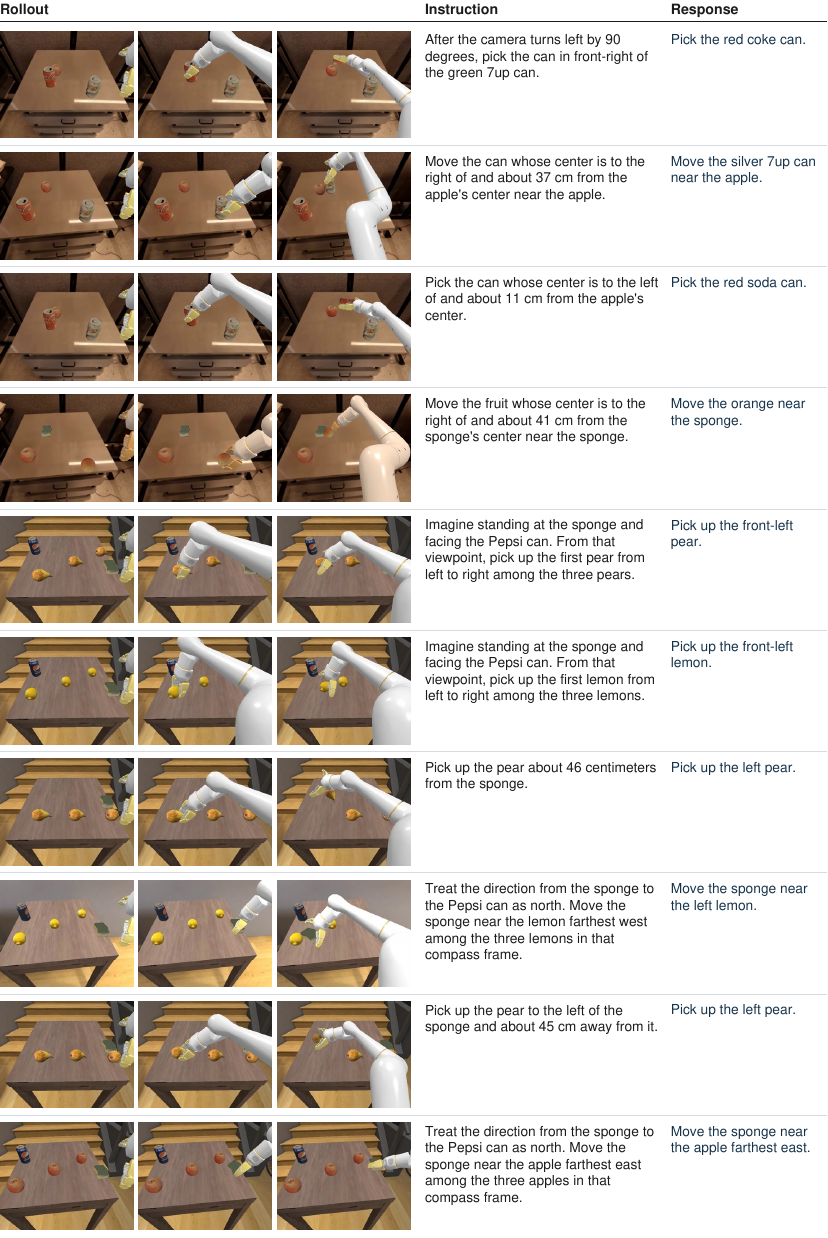}
\caption{\textbf{Spatial Reasoning rollouts.} Successful examples shown
as in Figure~\ref{fig:app_sref_examples}; failure cases appear in
Figure~\ref{fig:app_failure_examples}.}
\label{fig:app_srsn_examples}
\end{figure}

\section{Real-World Experiments}
\label{app:real_world}

We use a Franka Research~3 arm, Robotiq gripper, and three Intel
RealSense D435i cameras (two external, one wrist) at $640\times480$
(Figure~\ref{fig:realworld}). The task is to place the $k$-th bread slice
from the left on the near or far plate amid clutter and flower occlusions.
References use the robot frame; ordinals include the non-target slice
on the cutting board. We collect 200 successful tele-operation demonstrations
(1.2 hours at 10\,Hz) across 12 arrangements of three to seven slices and
14 instructions covering ordinals first through seventh, resetting the
scene with fixed plates between demonstrations. Policies receive three
RGB views and the instruction, without proprioception. Actions are
robot-frame end-effector translation and rotation-vector deltas plus a
binary gripper command, normalized to $[-1,1]$ by the 1st and 99th
percentiles. Our annotation pipeline (Appendix~\ref{sec:supp data pipeline})
uses GPT-5.6 to produce 1,213 Spatial Manipulation QA and 1,226 Spatial Scene QA from RGB.

All models train for 25,000 updates with batch size 256 and 16-step chunks.
SpaVLA starts from its final Stage-3 checkpoint (Section~\ref{sec:training}),
retaining its objectives with $\lambda_{\mathrm{text}}=0.1$.
Peak learning rates for language, visual/fusion, and action modules are
$1\times10^{-5}$, $5\times10^{-6}$, and $5\times10^{-5}$, respectively,
with 1\% warmup and cosine decay. VQA and robot data are mixed at 3:1;
robot examples use Spatial Manipulation QA with probability 0.7 and original
instructions otherwise. VQA combines the Stage-3 mixture, upsampled
ordinal-position QA, and real-robot Spatial Scene QA.
$\pi_{0.5}$ and InstructVLA start from their co-trained checkpoints
(Appendix~\ref{app:eval_checkpoints}), sharing views, action normalization,
and chunk length while retaining native losses and preprocessing.
$\pi_{0.5}$ trains on demonstrations with original instructions;
InstructVLA uses SpaVLA's mixture and Spatial Manipulation QA, with answers
preceding action-conditioning meta tokens.

\begin{figure*}[t]
\centering
\includegraphics[width=\textwidth]{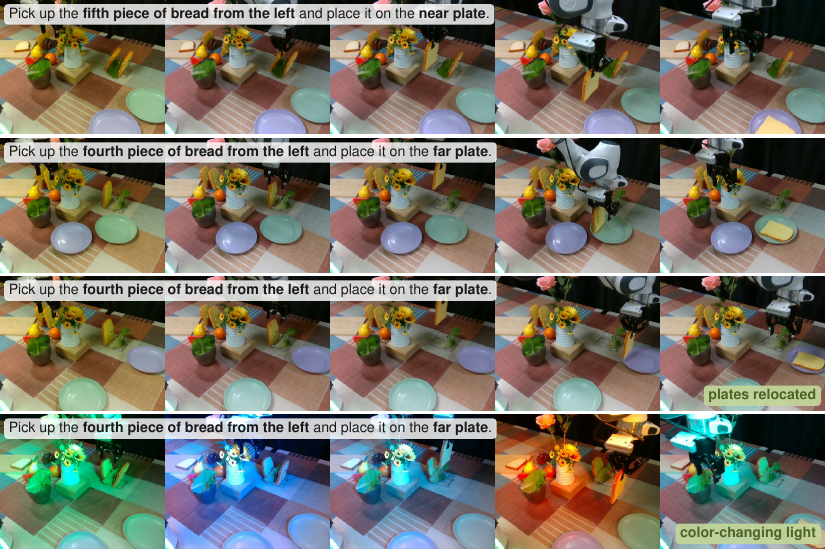}
\caption{Real-world SpaVLA rollouts, with five external-camera frames
per instruction and target phrases in bold.
The last three rows repeat one instruction with relocated plates
and changing lighting.}
\label{fig:real_rollouts}
\end{figure*}

Models execute four actions per chunk; SpaVLA acts directly from the
instruction. Evaluation uses 18 trials each for in-domain and unseen
slice arrangements with the same occlusions, and 16 each for relocated
plates and changed lighting. Both relocated plates move over 20\,cm
from training positions. Success requires the requested slice on the
requested plate (Figure~\ref{fig:real_rollouts}).

\section{Limitations}
\label{sec:limitations}

Our experiments cover Google Robot, WidowX, and LIBERO in simulation and one
Franka setup in the real world; extending SpaVLA to additional embodiments,
such as mobile or bimanual manipulators, and to longer-horizon tasks is left
to future work. Under changed illumination, SpaVLA still outperforms both
baselines, though its success rate decreases to 56.3\%, suggesting room to
further improve visual robustness, for example through lighting augmentation.
During answer-conditioned evaluation, SpaVLA retains one spatial answer per
episode, or per instruction in the GPT-6 loop; re-generating answers as the
scene evolves could recover from early errors at the cost of additional
inference latency.
Finally, VGGT and DINOv2 remain frozen and the simulated policies omit
proprioceptive state, while spatial training introduces a modest trade-off on
MMBench relative to the Qwen3-VL backbone (81.2\% versus 83.5\%), which could
be mitigated by a larger share of general multimodal supervision.

\end{document}